\documentclass[11pt]{article}
\usepackage[margin=1in]{geometry}
\usepackage{times}
\usepackage{latexsym}
\usepackage[T1]{fontenc}
\usepackage[utf8]{inputenc}
\usepackage{microtype}
\usepackage{inconsolata}
\usepackage{graphicx}
\usepackage{booktabs}
\usepackage{enumitem}
\usepackage{tabularx}
\usepackage{array}
\newcolumntype{L}[1]{>{\raggedright\arraybackslash}p{#1}}
\newcolumntype{C}[1]{>{\centering\arraybackslash}p{#1}}
\newcolumntype{R}[1]{>{\raggedleft\arraybackslash}p{#1}}
\usepackage{longtable}

\usepackage{amsmath,amssymb}
\usepackage{listings}
\usepackage{xcolor}
\usepackage[round]{natbib}
\usepackage[font=small,labelfont=bf]{caption}
\usepackage[colorlinks=true,linkcolor=blue!50!black,citecolor=blue!50!black,urlcolor=blue!50!black]{hyperref}
\renewenvironment{table*}[1][htbp]{\begin{table}[htbp]}{\end{table}}
\renewenvironment{figure*}[1][htbp]{\begin{figure}[htbp]}{\end{figure}}

\makeatletter
\renewcommand{\@maketitle}{%
  \newpage
  \null
  \vskip -3em%
  \begin{center}%
  {\LARGE\bfseries \@title \par}%
  \vskip 1em%
  {\large \begin{tabular}[t]{c}\@author\end{tabular} \par}%
  \end{center}%
  \vskip 0.5em}
\makeatother

\makeatletter
\renewcommand\@makefntext[1]{\parindent1em\noindent\hb@xt@1.8em{\hss\@makefnmark}#1}
\makeatother

\title{Peer Check: When a Second Model Beats Self-Assessed Confidence in Binary LLM Classifiers}

\author{Melvin Smith Sam Bruce$^{*\dagger}$ \\
  Independent Researcher \\
  \texttt{melvinsmithsms@gmail.com}
  \and
  Vignesh Balaji$^{*\dagger}$ \\
  Independent Researcher \\
  \texttt{bv1494@gmail.com}}

\date{}

\makeatletter
\renewcommand\section{\@startsection{section}{1}{\z@}%
  {-3.5ex \@plus -1ex \@minus -.2ex}{2.3ex \@plus .2ex}%
  {\normalfont\Large\bfseries}}
\renewcommand\subsection{\@startsection{subsection}{2}{\z@}%
  {-3.25ex \@plus -1ex \@minus -.2ex}{1.5ex \@plus .2ex}%
  {\normalfont\large\bfseries}}
\renewcommand\subsubsection{\@startsection{subsubsection}{3}{\z@}%
  {-3.25ex \@plus -1ex \@minus -.2ex}{1.5ex \@plus .2ex}%
  {\normalfont\normalsize\bfseries}}
\renewcommand{\@seccntformat}[1]{\makebox[1.6em][l]{\csname the#1\endcsname}}
\makeatother

\renewenvironment{abstract}{%
  \small\begin{center}{\bfseries Abstract}\end{center}
  \begin{quotation}\setlength{\parindent}{0pt}
\widowpenalty=10000 \clubpenalty=10000\noindent\ignorespaces}%
  {\end{quotation}}

\begin{document}
\maketitle
{\renewcommand{\thefootnote}{*}\footnotetext{Equal contribution.}}
{\renewcommand{\thefootnote}{$\dagger$}\footnotetext{Both authors are employed at Meta. This work was conducted independently, outside of work hours, without Meta data, compute, or other resources, and does not represent the views of Meta.}}

\begin{abstract}
Confidence scores for LLM classifiers usually come from the answering model itself. We ask when an independent second model adds information that self-assessment cannot. Across seven models and six development benchmarks, the answer depends on how close the two models are in accuracy. \emph{Peer Check} scores an answer by a second model's agreement with it, either averaged 50/50 with the answering model's stated confidence (no weights to fit) or added to a fitted stack of the answering model's own signals. With a peer within two accuracy points, the 50/50 average improves on stated confidence by 0.057 AUROC [0.032, 0.098] on development data; the gain shrinks by about 0.005 per point of accuracy gap, and models repeat their own answers on about 95\% of items, so the gain is not a second sample. We ran three pre-registered held-out rounds, each registering the next variant after the previous result. Test 1, using the fixed 50/50 average, confirmed the peer-zone gain over stated confidence (+0.054) but contradicted the hypothesis that it beats the best self-assessment method ($-$0.024): a simple average is not enough against a model's strongest own signal. Test 2 therefore registered a stack with weights frozen from other datasets; it fell short of significance (+0.019, $p=0.14$). Test 3 registered fitting that stack on each dataset's own labelled items, and confirmed it: a close peer adds 0.033 AUROC [0.014, 0.052] to the answering model's own stack, against 0.004 for one extra call to the answering model itself, holding with only 100 labelled items (+0.034). Judging the answer brings no detectable benefit over plain agreement. A peer whose errors fall on different items catches errors self-assessment misses, provided a close peer and a small labelled sample are available.
\end{abstract}

\section{Introduction}

When an LLM labels data for a binary classification task, a confidence score decides which labels are accepted, which go to a person, and which are escalated. Most such scores come from the answering model: the probability of its output tokens, a number it states, or a second look it takes at its own answer. Each of these draws only on the answering model itself, and may miss some of its errors.

A second model may make errors on different items. Agreement between models is a known uncertainty signal \citep{hamidieh2026complementing,gorbett2026disagreement,liu2026jury}, but it remains unclear when it outperforms self-assessment, how closely matched the second model must be, and whether any gain exceeds that of a second sample. We answer these questions for binary classification only, with a controlled, cost-accounted comparison; multi-class tasks are left for future work. We study two variants of \emph{Peer Check}, which scores an answer by a second model's agreement with it: a fixed 50/50 average with the answering model's stated confidence, which has no weights to fit, and a fitted variant, in which the peer's agreement is added to a logistic stack of the answering model's own signals. The fitted variant carries our confirmed held-out result; the 50/50 average is the simpler development-set instrument, and we keep the two claims separate throughout.

\noindent\textbf{Contributions.}
\begin{itemize}[leftmargin=1.4em,itemsep=0.35em,topsep=0.4em,parsep=0pt]
\item \textbf{A peer adds to self-assessment on new datasets.} In the third of three pre-registered held-out rounds (Section~\ref{sec:heldout}), across twelve datasets frozen in a commit before any model call, a peer within two points adds 0.033 AUROC (95\% CI [0.014, 0.052], $p < 0.001$) to a logistic stack of the answering model's stated confidence, self-judge, and token probabilities. Fit on 408 to 500 labelled items per dataset, or just 100 items (+0.034 [0.015, 0.052], with the peer zone also chosen on those 100), the gain is positive on all ten datasets and six answering models with a peer in range. Weights carried over from other datasets do not transfer (Section~\ref{sec:heldout}).
\item \textbf{The peer boundary.} With the more accurate model answering, a peer within two accuracy points improves on its stated confidence by 0.057 AUROC (95\% CI [0.032, 0.098], resampling datasets). After Benjamini--Hochberg correction, no model pair on any dataset with an accuracy gap under two points is significantly worse than stated confidence (a descriptive count, not a non-inferiority test). The gain shrinks by 0.0049 AUROC per point of accuracy gap [0.0037, 0.0066], and with a learned weight a much weaker peer is down-weighted and largely stops hurting. On the development datasets, within one point, it also edges out the answering model's best single self-assessment method, chosen on the other half of the items (+0.020 [0.006, 0.026]); this comparison was not repeated on held-out data and should be read as development-only and fragile; the held-out counterpart is in Section~\ref{sec:heldout}.
\item \textbf{A peer, not more samples.} The gain is not extra compute. Label-only self-consistency is nearly degenerate on binary tasks: a model's samples are unanimous on a median 95\% of items. With the peer restricted to models whose one call costs no more than the k self-consistency samples, Peer Check exceeds self-agreement over all five samples by 0.093 AUROC (significantly better after Benjamini--Hochberg correction in 16 of 23 cells, worse in 1) and over three samples by 0.088 (better in 23 of 29, worse in none). On held-out data, one extra call to the answering model itself adds only 0.004 against the peer's 0.033 (Section~\ref{sec:heldout}). A peer disagrees where errors are, and same-family peers suggestively help less than cross-family ones (suggestive, not a test; Section~\ref{sec:why}).
\item \textbf{Agreement, not judging.} With one generic, rubric-free prompt, having the peer judge the answer brings no detectable benefit over its plain agreement (differences 0.000 to +0.010 AUROC across 9 judge-dataset results: Sonnet judging GPT-4.1 on six
datasets, Opus judging Sonnet on three); equivalence within $\pm$0.02 is shown in 5 of the 9.
\item \textbf{Self-assessment depends on the model.} Stated confidence improves with capability (AUROC 0.56 to 0.87; Spearman 0.96 with accuracy over seven models); token probabilities beat it on open models but saturate on GPT-4.1; self-critique helps some models at 4.5 to 5.6 times the cost of stated confidence. Since the peer must be close in capability, Peer Check is most useful once a deployment already uses the strongest model it can afford.
\end{itemize}

\begin{figure*}[t]\centering
\IfFileExists{figs/fig1.pdf}{\includegraphics[width=\linewidth]{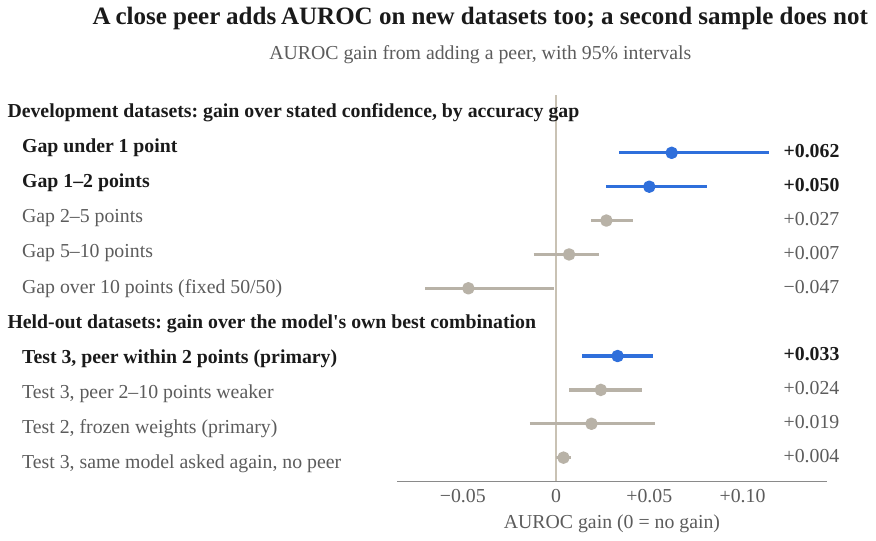}}{\fbox{\parbox{0.9\linewidth}{\centering Figure 1 placeholder: see CHANGES.md}}}
\caption{Peer Check's AUROC gain with 95\% intervals. Top: the six development datasets, over stated confidence, by the accuracy gap between the two models (Section~\ref{sec:peer}). Bottom: the pre-registered held-out tests, over a fitted stack of the answering model's own signals, with one extra call to the answering model for comparison (Section~\ref{sec:heldout}).}\label{fig:main}\end{figure*}

\section{Setup}\label{sec:setup}

\textbf{Development datasets.} Six binary benchmarks, used in Sections 3.1--3.4: SST-2 \citep{socher2013recursive} and DynaSent Round 2 \citep{potts2021dynasent} for sentiment, MNLI \citep{williams2018broad} and ANLI \citep{nie2020anli} for natural language inference, binarized as entailment vs. not, BoolQ \citep{clark2019boolq} for yes/no questions and WinoGrande \citep{sakaguchi2020winogrande} for pronoun resolution, with 1,000 items each sampled with seed 0 (all 480 for DynaSent Round 2); Appendix~\ref{app:b} lists them with sources, splits and label mappings.

\textbf{Held-out datasets.} Three pre-registered tests (Section~\ref{sec:heldout}) use 27 further binary datasets: a first round on three datasets with all seven models, then two rounds of twelve datasets each with six models (Opus left out for cost), 716 to 1,000 items each. Each test's dataset list, analysis code and decision rule were frozen in a git commit before any model call on its datasets (commits \texttt{2bc3ca8}, \texttt{c7a0a51} and \texttt{fabf0f4}).\footnote{Public repository: \url{https://github.com/CR7SMS/confidence-map}}

\textbf{Models.} Seven models: Claude Opus 5.5, Claude Sonnet 5.5 and GPT-4.1 (closed) and DeepSeek-V3.2, Qwen3-235B-A22B-Instruct-2507 (hereafter Qwen3-235B), Qwen3-30B-A3B and Llama-3.1-8B-Instruct (open); the Claude models expose no token probabilities (nor, here, does DeepSeek-V3.2) and run at the API's default sampling, and Appendix~\ref{app:c} lists every model's settings.

\textbf{Methods.} Each self-assessment method is computed from the answering model alone; the second sample and self-consistency are compute controls. Every score is expressed as confidence in the answering model's VN answer: when a method (token probabilities, a self-judge, a critique, the judge) lands on a different label with confidence c, it counts as $1 - c$. The table defines every method; Appendix~\ref{app:i} gives each one's extra calls, sequential depth, cost, the models it ran on and its decoding settings. We also tried a three-level verbal scale (High / Medium / Low); it ranked answers worse than the 0--100 scale in pilot runs on three open models (AUROC 0.47 to 0.82, below the numeric scale in 11 of 12 model-dataset cells, with nearly every answer rated High), so we do not report it as a separate method.

\begin{table*}[t]\centering\normalsize\setlength{\tabcolsep}{6pt}\renewcommand{\arraystretch}{1.2}
\begin{tabularx}{\textwidth}{@{}L{0.24\textwidth}X@{}}\toprule
Method & Definition\\\midrule
Token probabilities (TL) & the probability of the generated label sequence (product of its token probabilities), read from the API's log-probabilities; the prompt is unchanged\\
Verbalized numeric (VN) & the prompt also asks the model to write, with its answer, how confident it is that the answer is correct, from 0 to 100\\
Self-judge (SJ) & in a new call, the model rates how likely its own VN answer is to be correct\\
Adversarial self-critique (ADV) & the model argues against its own answer, then re-rates its confidence\\
Merged self-critique (MRG) & the adversarial critique and the re-rating done in a single call\\
Self-consistency (SC) & the model answers $k$ more times, label only ($k=5$; 3 for Sonnet); the share of samples that agree is the confidence; self-agreement averages VN with the share that matches the VN answer\\
Second sample (control) & the model answers again with the same VN prompt; the second answer is scored against the first as a peer's would be\\
Peer Check & a second model answers with VN; agreement weighted by its confidence ($p_B$, formula below) is combined with the answering model's own signals: fixed 50/50 average with stated confidence, or fitted logistic stack (held-out variant)\\
Judge variant & the second model rates the answering model's answer with a generic, rubric-free judge prompt instead of answering itself\\
\bottomrule\end{tabularx}
\caption{Confidence methods compared.}\label{tab:methods}\end{table*}

\textbf{Peer Check.} A second model B answers the same item independently with VN. With labels $\hat{y}_A$, $\hat{y}_B$ and confidences $c_A$, $c_B$ $\in$ [0, 1] on an item, the peer's agreement with A's answer is
\[
p_B = \begin{cases}
c_B & \text{if } \hat{y}_B = \hat{y}_A,\\
1 - c_B & \text{otherwise,}
\end{cases}
\]
and the two variants combine it with A's own signals differently. The \emph{fixed} variant averages it 50/50 with A's stated confidence, $s = \tfrac{1}{2}(c_A + p_B)$, with no weights to fit; it is the development-set instrument of Sections~\ref{sec:peer}--\ref{sec:judging}. The \emph{fitted} variant, which carries our confirmed held-out result (Section~\ref{sec:heldout}), adds the logit of $p_B$ to a logistic stack of A's own signals (stated confidence, self-judge, and token probabilities where available), fit on labelled items from the same dataset. Here $c_A$ is A's verbalized confidence (VN, rescaled to [0, 1]); Section~\ref{sec:peer} separately reports a variant that uses the probability of A's generated label sequence instead. A learned-weight variant, $s_w = w c_A + (1-w)p_B$ with $w$ fit on the grid 0, 0.05, $\ldots$, 1 on held-out halves, shows a weaker peer can be down-weighted rather than hurting (Section~\ref{sec:peer}); it was added after the fixed-weight results and was not part of the pre-registered held-out tests, so we treat it as exploratory, distinct from the fitted stack above. Either variant costs the answering model's VN call plus one VN call of the peer, which can run in parallel; Appendix~\ref{app:i} gives each model's price per call. We also run a judge variant in which B rates A's answer with a generic, rubric-free prompt.

\textbf{Metric.} AUROC of the score for separating A's correct from incorrect answers, with paired bootstrap intervals (2,000 item resamples). Every self-only score and Peer Check score is computed on the same cached VN answer, so comparisons are paired. Selective-prediction (\citealp{geifman2017selective}; AURC, accuracy at 80\% and 90\% coverage) and calibration (ECE, Brier) results are in Appendix~\ref{app:g}; in the peer zone the Brier score is 0.056--0.057 for Peer Check against 0.060--0.064 for stated confidence, agreeing with the AUROC ranking. We report cost from recorded token usage at list price; in total the study's recorded calls cost about \$428 at list price (\$229 actually paid; Appendix~\ref{app:d}). Recalibration on labelled data (temperature or Platt scaling) is monotonic and cannot change AUROC, so it cannot substitute for a second opinion.

\textbf{Intervals.} Brackets give 95\% percentile bootstrap intervals. Throughout, a cell is one model, or one pair of models, on one dataset: the unit we score and count. For a single model and dataset, we resample items (2,000 resamples), paired so that two scores of the same answers share each resample. For results pooled over model pairs, we resample the six datasets (or the 21 unordered model pairs) instead, because pairs share items and models; for correlations across models, we resample models. Per-cell significance is Benjamini--Hochberg corrected at a 5\% false discovery rate. All selections (which model of a pair answers, its best self-assessment method, the learned weight and the gap bin) are cross-fitted: made on one random half of the items and evaluated on the other, then swapped, over 20 random splits.

\section{Results}
\subsection{Self-assessment depends on the model}\label{sec:self}

No self-assessment method is best for every model. Stated confidence rises with capability, token probabilities win where they are informative, self-critique helps some models at several times the cost, and label-only self-consistency is the weakest method for most models.

\begin{figure*}[t]\centering
\IfFileExists{figs/fig2.pdf}{\includegraphics[width=\linewidth]{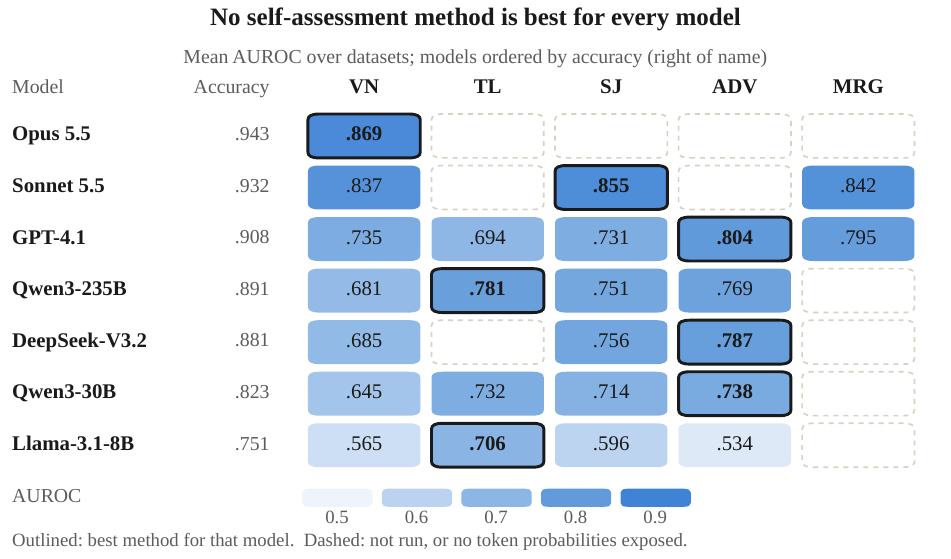}}{\fbox{\parbox{0.9\linewidth}{\centering Figure 2 placeholder: see CHANGES.md}}}
\caption{Self-assessment AUROC by model and method; outlined cells mark each model's best method. Each AUROC is a mean over the six datasets.}\label{fig:self}\end{figure*}

Item-bootstrap intervals on these means are about $\pm$0.02 to $\pm$0.03, so neighbouring models can overlap: Opus 0.869 [0.842, 0.892] against Sonnet 0.837 [0.812, 0.861]. The trend across the capability range is clear; the order of adjacent models is not. Appendix~\ref{app:h} gives every interval, including self-consistency, the second sample and (TL + VN)/2.

Verbalized confidence improves with capability, from 0.56 (Llama-3.1-8B) to 0.87 (Opus), and its rank across the seven models follows their accuracy (Spearman 0.96, 95\% CI [0.70, 1.00], resampling models). The strongest models also report lower confidence on items that other models find difficult: on correct answers, Opus and Sonnet drop from about 0.91 to 0.70 between items no other model misses and items most models miss, while GPT-4.1 drops only from 0.98 to 0.95 and Llama-3.1-8B not at all.

Token probabilities beat verbalized confidence on every open model, but they saturate on GPT-4.1: 92\% of its answers, and 64\% of its wrong answers, get a probability of at least 0.9999, and its TL AUROC (0.69) falls below its VN (0.74). No strong closed model in our set exposes token probabilities, so we cannot say whether they would beat VN at the top
tier. Averaging the two, (TL + VN)/2, is a strong baseline, best for Qwen3-235B (0.793 vs 0.681 VN alone; Section~\ref{sec:peer}).

Self-critique helps some models, at a high cost. Adversarial critique lifts GPT-4.1 from 0.735 to 0.804, Qwen3-235B from 0.681 to 0.769, Qwen3-30B from 0.645 to 0.738 and DeepSeek-V3.2 from 0.685 to 0.787, but not Llama-3.1-8B (0.534 against 0.565). Counting the answer call, it costs 4.5 to 5.6 times as much as stated confidence. The merged single-call version costs 2.9 to 3.1 times as much and keeps most of the gain on GPT-4.1 (0.795); on Sonnet it adds only 0.005 over VN and stays below Sonnet's self-judge (0.855).

Every method gets worse on harder tasks. Within each model, AUROC correlates with the model's accuracy on the dataset at 0.74 [0.53, 0.80] for VN, 0.77 [0.49, 0.80] for SJ, 0.78 [0.49, 0.82] for ADV and 0.87 [0.64, 0.91] for TL (mean within-model Spearman over datasets; item-bootstrap intervals). Opus is the exception for VN (0.26).

\subsection{A second opinion helps only from a peer}\label{sec:peer}

We pair every two models on every dataset (126 cells from 21 unordered pairs), let the more accurate one answer, and score its answers with Peer Check. The gain over the answering model's stated confidence falls steadily with the accuracy gap.

\begin{figure*}[t]\centering
\IfFileExists{figs/fig3.pdf}{\includegraphics[width=\linewidth]{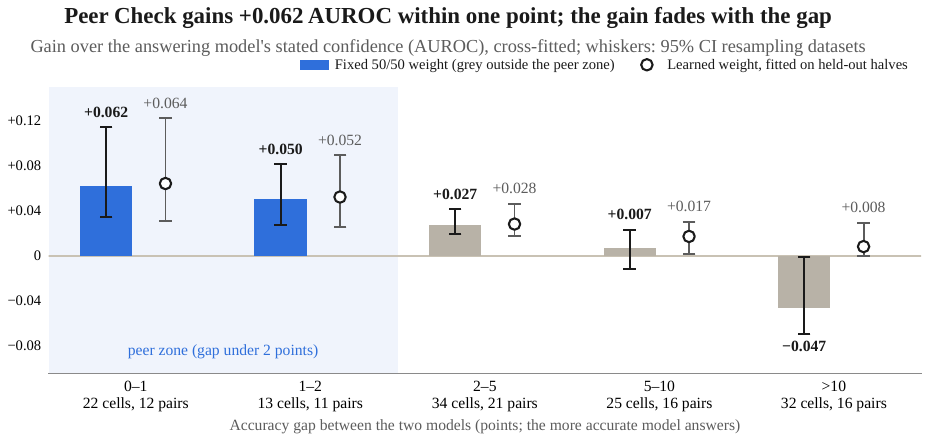}}{\fbox{\parbox{0.9\linewidth}{\centering Figure 3 placeholder: see CHANGES.md}}}
\caption{Peer Check's gain over stated confidence on the development datasets, by the accuracy gap between the two models. Bars: fixed 50/50 weight; circles: learned weight; whiskers: 95\% intervals resampling datasets.}\label{fig:gap}\end{figure*}

Within one point, Peer Check improves on stated confidence by 0.062 (95\% CI [0.034, 0.114], resampling datasets; 22 cells from 12 model pairs), and by 0.050 [0.027, 0.081] at 1--2 points; pooled over the peer zone (gap under 2 points; 35 cells, 15 pairs) the gain is 0.057 [0.032, 0.098]. Against the answering model's best self-assessment method, chosen on the other half of the items, it is ahead by 0.020 [0.006, 0.026] within one point, not detectably different at 1--2 points (+0.007 [$-$0.009, +0.018]), and behind from 2 points on ($-$0.009 at 2--5, $-$0.118 beyond 10). Adding self-consistency, the second sample and merged critique to the candidate self methods leaves the within-one-point margin at +0.019 [0.006, 0.024]. Opus ran stated confidence only, so its best self method is that by default; without the records where Opus answers, the margin is +0.024 [0.009, 0.032]. This is a demanding comparison: the best method is picked from four using labels, and in 30\% of within-one-point records it is self-critique, which costs 4.5 to 5.6 times stated confidence. It was not repeated on the held-out datasets, so it is development-only evidence; the confirmed held-out result is against a fitted stack of the answering model's stated confidence, self-judge and token probabilities (Section~\ref{sec:heldout}).

After Benjamini--Hochberg correction across all 126 cells, Peer Check is significantly better than stated confidence in 11 of 22 cells within one point and 6 of 13 at 1--2 points, and significantly worse in none of them. With a fixed 50/50 weight it is significantly worse in 14 of 32 cells beyond 10 points; with the learned weight, in 4.

\textbf{A much weaker peer need not hurt.} With a fixed 50/50 weight, Peer Check loses 0.047 [0.001, 0.070] to stated confidence beyond 10 points; a cross-fitted weight removes the loss (+0.008 [0.000, +0.029]) by giving the answering model weight 0.92, that is, by largely ignoring the peer. The removal is not complete: 4 of 32 cells beyond 10 points remain significantly worse, and with the weight fitted leaving one dataset out instead (Appendix~\ref{app:g}), Peer Check trails stated confidence slightly beyond 10 points (0.733 against 0.741). The fitted weight on the answering model rises with the gap, from 0.50 within one point to 0.92 beyond 10, but it does not move the boundary against the best self method (+0.021 within one point, $-$0.008 at 2--5).

Treated as continuous, the gain falls by 0.0049 AUROC per point of gap (95\% CI [0.0037, 0.0066] resampling model pairs, [0.0043, 0.0055] resampling datasets), controlling for both models' own stated-confidence AUROC, a same-family indicator and dataset; leaving
out any one dataset gives 0.0045 to 0.0053. The answering model's own AUROC is a second driver: a model whose stated confidence is already good gains less ($-$0.37 per AUROC unit, [$-$0.49, $-$0.24] resampling pairs).

\textbf{Token probabilities narrow the margin.} In the 17 peer-zone cells where the answering model exposes them (three models), averaging the peer's agreement with token probabilities instead of stated confidence scores 0.865 against 0.838 for the self-combination (TL + VN)/2, winning 12 of 17 cells (5 significantly, 1 significantly worse). When a much more accurate second model is available, a deployment would simply let it answer instead.

\textbf{Exploratory choices.} The bin edges, the 2-point peer threshold, the 50/50 average and the weight grid were chosen after seeing earlier results (Appendix~\ref{app:f}); the continuous slope does not depend on the bins. Cross-fitting guards the selections: the answering model changes between halves in 3.9\% of records, and the half-sample in-sample gains are within 0.005 of the cross-fitted ones. Cells share items and models, so cell counts overstate independent evidence; every interval above resamples datasets or model pairs.

\subsection{Why: the peer errs differently}\label{sec:why}

The gain does not come from spending more compute on the same model. We compare Peer Check with three ways of sampling the answering model again: a second VN sample scored exactly like a peer's answer, label-only self-consistency with k samples (vote share), and self-agreement, the average of stated confidence and the share of self-consistency samples that match the VN answer. The peer is chosen on one half of the items and scored on the other.

\begin{table*}[t]\centering\normalsize\setlength{\tabcolsep}{4pt}\renewcommand{\arraystretch}{1.25}
\begin{tabularx}{\textwidth}{@{}L{0.16\textwidth}C{0.13\textwidth}C{0.07\textwidth}C{0.09\textwidth}C{0.11\textwidth}C{0.09\textwidth}C{0.13\textwidth}C{0.11\textwidth}@{}}\toprule
Answering model & Second sample repeats answer & VN & Second sample & Self-agreement & SC vote share & Peer Check, peer within $\pm$2 pts & Peer Check, peer cost $\leq$ SC\\\midrule
Sonnet 5.5 ($k=3$) & 97.7--99.6\% & 0.837 & 0.840 & 0.845 & 0.567 & 0.886 & 0.890\\
GPT-4.1 & 97.1--99.5\% & 0.735 & 0.754 & 0.759 & 0.607 & 0.894 & 0.905\\
Qwen3-235B & 92.0--99.1\% & 0.681 & 0.756 & 0.742 & 0.569 & 0.907 & 0.793\\
DeepSeek-V3.2 & 85.2--98.0\% & 0.685 & 0.726 & 0.779 & 0.698 & 0.860 & 0.801\\
Qwen3-30B & 96.1--99.3\% & 0.645 & 0.664 & 0.674 & 0.547 & 0.803 & 0.847\\
Llama-3.1-8B & 65.6--96.5\% & 0.565 & 0.618 & 0.649 & 0.595 & 0.821 & no eligible peer\\
\bottomrule\end{tabularx}
\caption{Mean AUROC over the six datasets ($k=5$ unless noted); the agreement range is over datasets. The two Peer Check columns average only the datasets where an eligible peer exists, and some cells cover half the items, so differences between columns are not the paired margins; those are in Appendix~J.}\label{tab:sc}\end{table*}

Self-consistency is nearly degenerate on binary tasks. The samples are unanimous on a median 95\% of items (31\% to 100\% across model-dataset cells), so the vote share is mostly 1.0 and ranks answers poorly (AUROC 0.51--0.76, below stated confidence in 26 of 36 cells). Combined with stated confidence, three samples add 0.044 and one resampled stated confidence 0.035 on average. Restricted to peers whose one call costs no more than the k self-consistency calls, Peer Check exceeds self-agreement over all five samples by 0.093 AUROC on average (significantly better after Benjamini--Hochberg correction in 16 of 23 model-dataset cells, significantly worse in 1) and self-agreement over three samples by 0.088 (better in 23 of 29, worse in none), and the resampled score by 0.100 (better in 23 of 29, worse in none). These use one random split to choose the peer; repeating the choice over 20 splits, with every score on the same items, gives 0.091 [0.068, 0.117], 0.088 [0.066, 0.113] and 0.096 [0.073, 0.121] (95\% intervals resampling datasets). Llama-3.1-8B cannot be tested this way: no peer within 2 points is as cheap as its own samples. Appendix~\ref{app:j} breaks the comparison down by answering model, number of samples and cost.

A model's samples repeat its answer, so they add little; a peer disagrees more often, and its disagreements fall on the answering model's errors.

\textbf{Repeat-run stability.} Each configuration ran once (seed 0); the second VN call doubles as a repeat run. Repeating the identical request changes Claude Sonnet 5.5's answer on 0.4--2.3\% of items (default sampling; mean confidence change 0.006--0.028). A temperature-1 resample changes GPT-4.1's answer on 0.5--2.9\% of items, Qwen3-30B's on 0.7--3.9\%, Qwen3-235B's on 0.9--8.0\%, DeepSeek-V3.2's on 2.0--14.8\% and Llama-3.1-8B's on 3.5--34.4\%, most on WinoGrande and ANLI. Repeat-run accuracy differs from the first run by at most 3.5 points.

\textbf{Family matters in the same direction.} In the gap regression, a same-family pair (Sonnet and Opus; the two Qwen models) gains 0.016 AUROC less than a cross-family pair at the same gap (95\% CI [0.008, 0.020] resampling datasets; [$-$0.007, +0.042] resampling model pairs). With 12 same-family cells, this is supporting evidence rather than a test.

\textbf{Shared errors limit what agreement can detect.} Of 184 items on which GPT-4.1, Sonnet and Opus all give the same non-gold answer (3.4\%), one author's verdicts on 53 of them were 19 wrong gold labels, 29 ambiguous items and 5 clear model mistakes (an LLM annotator gave 17, 34 and 2; the author saw those verdicts while judging). Much of the apparent ceiling is label noise. Using the peer's answer rather than only checking with it would not help: in the peer zone the two models agree on 94\% of items, and a two-model ensemble is no more accurate than the answering model (0.930 against 0.933).

\subsection{Agreement, not judging}\label{sec:judging}

With a generic, rubric-free judge prompt, asking the peer to judge the answer brings no detectable benefit over its plain agreement. We compare the judge's confidence in A's answer with the peer's agreement score $p_B$, each used alone. With Sonnet judging GPT-4.1's answers, judge minus agreement is +0.004 to +0.010 across six datasets, and every interval includes zero (widest [$-$0.007, +0.031]). With Opus judging Sonnet's answers on the three hardest datasets, it is +0.001 [$-$0.008, +0.010], +0.010 [$-$0.006, +0.026] and 0.000 [$-$0.016, +0.014]. No 95\% interval of the nine excludes zero. The two are statistically equivalent within $\pm$0.02 AUROC (TOST, 90\% CI) in only 5 of the 9 cells; in the other 4, a judge advantage of up to 0.027 cannot be excluded. On the items where the two models disagree, the judge is ahead in 7 of 9 cells, significantly in 1 (GPT-4.1 on WinoGrande).

The reason is structural. Our judge prompt holds only the task and the answer, so where the two models agree, the peer's judgment of the answer is its judgment of its own answer: 5,066 of 5,480 judge requests were identical to Sonnet's self-judge requests. Only disagreements can add information, and agreement already captures them.

A judge from a weaker model hurts like a weaker peer: GPT-4.1 judging Sonnet is significantly worse than Sonnet's self-judge on four of six datasets, from $-$0.14 [$-$0.18, $-$0.10] to $-$0.17 [$-$0.25, $-$0.08]. These results hold for a generic, rubric-free judge prompt on single-label tasks; a judge given label definitions or worked examples may do better, and for open-ended outputs, where agreement is undefined, a judge is the only option. Companion work by the same authors studies where LLM-judge agreement with human labels breaks down, at the decision boundary \citep{balaji2026agreement}; here the question is narrower: whether judging beats plain agreement as a confidence signal, and it does not detectably do so.

\subsection{Held-out tests: three pre-registered rounds}\label{sec:heldout}

The peer gain replicates on new tasks under pre-registered rules. We ran three pre-registered held-out rounds, and report all three, including the hypotheses that failed. In the third round, on twelve datasets none of our models had seen in this study, a peer within two accuracy points adds 0.033 AUROC (95\% CI [0.014, 0.052]) to a fitted stack of the answering model's stated confidence, self-judge and token probabilities. One extra call to the answering model itself adds 0.004.

\textbf{Design.} Test 1 used PAWS, StrategyQA and FEVER (1,000 items each, all seven models) and tested the fixed 50/50 Peer Check. Tests 2 and 3 each used twelve binary datasets not used anywhere above, with six models (Opus left out for cost), and tested the fitted stack. Each test was frozen in a git commit before any model call on its datasets, with the analysis code, the dataset list and the decision rule (test 1: \texttt{2bc3ca8}, 30 Nov 2026; test 2: \texttt{c7a0a51}, 30 Nov 2026; test 3: \texttt{fabf0f4}, 1 Dec 2026). Note the peer-zone definition changed after test 1: test 1 used a one-sided gap (calibration winner answers, gap under two points), tests 2--3 use ordered pairs with an absolute accuracy gap below two percentage points (the peer zone), so the estimands are not identical. Test 2 used CSQA2 \citep{talmor2021commonsenseqa}, BBH binary subtasks \citep{suzgun2023bigbench}, ETHICS commonsense \citep{hendrycks2021aligning}, LegalBench international citizenship questions \citep{guha2023legalbench}, TruthfulQA in its binary-choice setting \citep{lin2022truthfulqa}, PubMedQA \citep{jin2019pubmedqa}, LegalBench diversity (rule application), HaluEval dialogue \citep{li2023halueval}, ProcessBench \citep{zheng2025processbench}, CLadder \citep{jin2023cladder}, implicature \citep{ruis2023goldilocks} and DynaHate \citep{vidgen2021learning}. Test 3 used ProofWriter depth 3--5 \citep{tafjord2021proofwriter}, LogicBench \citep{parmar2024logicbench}, LegalBench privacypolicy QA, MEDEC \citep{benabacha2025medec}, BigToM \citep{gandhi2023social}, XCOPA \citep{ponti2020xcopa}, TabFact \citep{chen2020tabfact}, EquiBench \citep{wei2025equibench}, SelfAware \citep{yin2023know}, SciTab \citep{lu2023scitab}, HC3 \citep{guo2023chatgpt} and LegalBench supply-chain disclosure, 868 to 1,000 items each.

\textbf{Contrast.} For answering model A, SELF is an L2-regularized logistic regression on the logits of A's own signals (VN, self-judge, and token probabilities where A exposes them). SELF+P adds the logit of the peer's agreement $p_B$. Both are fit on one half of the items and scored on the other, over 20 random splits. Signals enter as logits clipped to [0.0001, 0.9999]. Each model of a pair takes a turn as the answering model, so an unordered pair contributes up to two records per dataset. A pair is in the peer zone on a split when the two models' accuracies differ by less than two points on the fitting half. A record is one answering model, peer and dataset with at least 10 of its 40 halves in the zone; intervals
resample datasets and answering models together (two-way cluster bootstrap, 2,000 draws), and p-values are one-sided (with 2,000 draws the smallest attainable is 0.0005, reported as $p < 0.001$).

\textbf{Test 1 confirmed} the peer zone and the slope, and contradicted the best-self comparison. Its primary hypotheses were that the fixed 50/50 Peer Check beats stated confidence in the peer zone (H1) and that the gain falls with the accuracy gap (H2); a secondary hypothesis (H3) was that within one point it beats the answering model's best self-assessment method. H1 was confirmed: +0.054 [+0.045, +0.063] in the peer zone (12 cells). H2 was confirmed: slope $-$0.0075 AUROC per point [$-$0.0084, $-$0.0066]. H3 was contradicted: within one point, Peer Check trailed the best self method by $-$0.024 [$-$0.039, $-$0.010]. Test 1 is thus the first held-out evidence that the fixed average beats stated confidence but not the best self-assessment method, a pattern tests 2 and 3 repeat; it motivated testing the fitted stack instead.

\textbf{Test 2 did not confirm its primary.} Its primary used stacking weights frozen from earlier data instead of fitting them on each new dataset, and the gain was not significant: +0.019 [$-$0.014, +0.053], $p = 0.14$. The frozen weights were one logistic stack per set of available self signals, fit on the pooled items of nine earlier datasets (the six above plus PAWS, StrategyQA and FEVER) wherever the pair's accuracy gap was under two points, with each pair and dataset weighted equally. We did not isolate the cause of the failure; one plausible reason is that each signal's scale and offset shift across tasks, which per-dataset fitting absorbs but frozen weights cannot. The same contrast with weights fit on each dataset, reported only descriptively, was +0.031 [0.012, 0.058]. Because we chose that version after seeing it, test 3 registered it as its single primary and ran it on twelve more datasets. Test 3 is therefore a pre-registered test of a revised analysis chosen after test 2, not a second test of test 2's hypothesis.

\begin{table*}[t]\centering\normalsize\setlength{\tabcolsep}{6pt}\renewcommand{\arraystretch}{1.3}
\begin{tabularx}{\textwidth}{@{}L{0.33\textwidth}L{0.315\textwidth}L{0.315\textwidth}@{}}\toprule
Contrast, peer zone & Test 2 & Test 3\\\midrule
SELF+P $-$ SELF, weights fit on each dataset & +0.031 [0.012, 0.058],\newline descriptive & +0.033 [0.014, 0.052], $p<0.001$,\newline primary: confirmed\\
SELF+P $-$ SELF, weights frozen from earlier data & +0.019 [$-$0.014, +0.053], $p=0.14$,\newline primary: not confirmed & +0.021 [$-$0.020, +0.052],\newline descriptive\\
Peer Check $-$ stated confidence & +0.101 [0.056, 0.140] & +0.053 [0.001, 0.101]\\
SELF+P $-$ (SELF+resample, one extra call added to SELF) & --- & +0.029 [0.012, 0.049],\newline descriptive (added after test 3)\\
\bottomrule\end{tabularx}
\caption{Pre-registered held-out tests 2 and 3 (test 1 is reported in the text).}\label{tab:heldout}\end{table*}

\textbf{Test 3 confirmed its primary.} The test-3 gain covers 61 records from 31 model-pair cells on 10 datasets; TabFact and HC3 had no pair within two points. It is positive on all 10 datasets (+0.014 to +0.048) and for all six answering models, smallest for Sonnet (+0.009) and Qwen3-235B (+0.013) and largest for Llama-3.1-8B (+0.054) and GPT-4.1 (+0.062). The area under the risk--coverage curve falls by 0.024 [0.010, 0.040]. With a peer 2 to 10 points weaker, the gain is +0.024 [0.007, 0.046] over all 12 datasets. In added checks after the test, the result held under every variation we tried (Appendix~\ref{app:l}). A bootstrap that also resamples the peer model gives [0.011, 0.061]. Leaving out any one model (as answerer and peer) or any one dataset keeps the estimate between +0.028 and +0.038, with every
interval above zero. Zones of |gap| under 1, 3 and 5 points give +0.031, +0.036 and +0.039, and changing the stack's L2 strength from 0.01 to 100 moves the estimate by at most 0.002. Peer-zone membership is itself noisy: the half-sample accuracy gap has a standard error of about 2 points, so most pairs fall in the zone on only some of the 40 halves. The threshold checks show the gain does not hinge on that boundary; unlike the fixed 50/50 average, the fitted stack learns how much weight to give the peer.

\textbf{The peer is not a second sample, here either.} After test 3, and outside its registration, we gave every answering model one extra VN call at temperature 1 on the test-3 items, the same number of calls as the peer (whose call runs at temperature 0, so the resample has every chance to differ). Added to SELF, the resample gains +0.004 [0.000, +0.008]; the peer beats it by +0.029 [0.012, 0.049], for all six answering models and all 10 datasets, and still adds +0.030 on top of it. With a weaker peer the margin is +0.021 [0.005, 0.042]. The two calls match in number, not in dollars: the peer's call cost a median 1.02 times the resample (0.02 to 61 times across the 60 records). On the 30 records where the peer cost no more than the resample, it still beat it by +0.024 [0.004, 0.043].

\textbf{What does not transfer across datasets.} Weights frozen from other datasets were not significant in either test. Nor did the fixed 50/50 Peer Check, which has no weights to fit, beat the answering model's own signals: against its best single self method, chosen on the calibration half, it is $-$0.022 [$-$0.099, +0.048] in test 2 and +0.008 [$-$0.045, +0.048] in test 3, and against the fitted SELF stack $-$0.048 and $-$0.016 (descriptive, added after test 3). It does beat stated confidence in both (+0.101 and +0.053). Out of sample, the gain over self-assessment is established for the fitted stack, not for the fixed average. The gain requires labels from the target dataset, but relatively few suffice. Fitting both stacks on 25, 50, 100 or 200 labelled items of the calibration half instead of all of it gives +0.025, +0.026, +0.030 and +0.033, every interval above zero. The peer zone, which is defined by accuracy, also needs labels and is noisier to choose from few; with the same 100 labels for both, the gain is +0.034 [0.015, 0.052] (descriptive, added after test 3; Appendix~\ref{app:l}).

\section{Related work}

\textbf{Agreement as uncertainty.} Disagreement between models has been used as an uncertainty signal for free-form generation \citep{hamidieh2026complementing} and for correctness detection, where a second model's likelihood of the first model's answer beats within-model entropy \citep{gorbett2026disagreement}; Peer Check instead uses only the second model's answer and stated confidence, so it also works with closed models that expose no token probabilities. Cross-model consensus beats self-consistency for answer selection \citep{liu2026jury} and drives cost-saving cascades \citep{kolawole2025cascading}, and multi-model
ensembles improve calibration on binary prediction \citep{kruse2025information}. Closest to our fitted variant, Calib-n \citep{xia2025influences} trains an auxiliary encoder on several LLMs' answers to predict each answer's correctness on open-ended QA, using labelled data from each dataset, and APRICOT \citep{ulmer2024calibrating} learns one model's confidence from its question and answer text. We instead use one peer's agreement as a scalar signal next to the answering model's own signals, study when the accuracy gap makes it help or hurt, and compare it with spending the same calls on self-consistency. Panels of judges from different families \citep{verga2024juries} and multi-agent debate \citep{du2024debate} also combine models, but to evaluate or improve answers rather than to score confidence. Wrong answers co-occur across model families in a small, exploratory cross-family check \citep{ding2026agree}, and correlated errors make nine LLM judges behave like about two independent votes \citep{kohli2026judges}. We do not claim novelty for the agreement signal itself; instead, we test when it beats self-assessment on binary classification, accounting for weaker partners, matched-cost self-consistency, a judge ablation, and API costs.

\textbf{Self-assessment and sampling.} P(True)-style self-evaluation goes back to \citet{kadavath2022know}; verbalized confidence can beat token probabilities for RLHF-tuned models \citep{tian2023calibration} but is overconfident and model-dependent \citep{xiong2024express}; multi-sample methods such as UF Calibration \citep{zhang2024calibrating} separate uncertainty about the question from fidelity to the chosen answer (survey: \citealp{geng2024survey}). Self-consistency votes over a model's own samples \citep{wang2023selfconsistency}; on binary labels it reduces to a vote share, which we find nearly degenerate. A model predicts its own correctness no better than other models predict it \citep{xiao2026generalized}, and LLM evaluators favour their own generations \citep{panickssery2024evaluators}. Appendix~\ref{app:k} gives the extended related work.

\section{Discussion and conclusion}

A model's own signals miss some of its errors. Its token probabilities, its stated confidence and its self-critique all come from the same model, and its own samples mostly repeat it: on our binary tasks they are unanimous on a median 95\% of items, so self-consistency is nearly degenerate. A peer of similar accuracy errs on partly different items, so its disagreements flag some errors that the answering model's own signals miss. A clearly weaker model disagrees mostly where it is wrong itself, which is why its opinion hurts at a fixed equal weight; a learned weight largely down-weights it.

\begin{figure*}[t]\centering
\IfFileExists{figs/fig4.pdf}{\includegraphics[width=\linewidth]{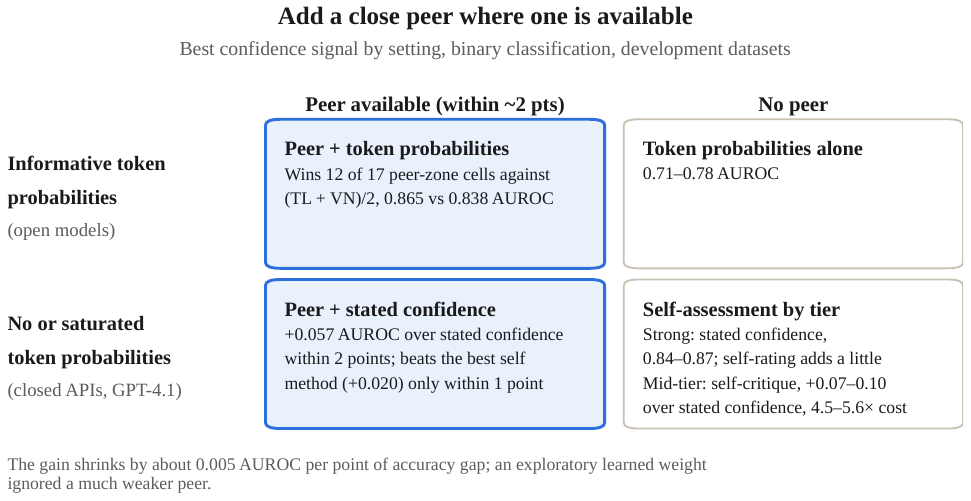}}{\fbox{\parbox{0.9\linewidth}{\centering Figure 4 placeholder: see CHANGES.md}}}
\caption{The best confidence signal by setting. Rows: whether the answering model exposes informative token probabilities. Columns: whether a peer within about two accuracy points is available. Numbers are from Sections~\ref{sec:self} and~\ref{sec:peer}; the within-one-point best-self margin (+0.020) is development-only and fragile, and was not confirmed held out (Section~\ref{sec:heldout}).}\label{fig:map}\end{figure*}

The evidence sorts into two questions: is a peer available, and does the answering model expose informative token probabilities? Figure~\ref{fig:map} maps the best confidence signal for each combination.

With the fixed 50/50 average, a second opinion does not pay outside the peer zone on the development datasets: the gain shrinks by about 0.005 AUROC per point of accuracy gap, and from two points on the best self-assessment method is ahead. A fitted combination is more forgiving: in test 3, a peer 2 to 10 points weaker still added 0.024 [0.007, 0.046] to the answering model's own stack. On the development datasets, with the exploratory learned weight, querying a much weaker peer cost an extra call for no gain (and, when fit leave-one-dataset-out, slightly lower AUROC). If a much stronger model is affordable, letting it answer beats a weaker model with a second opinion. Peer Check is therefore an option where other improvements run out: when a deployment already runs the strongest model it can afford and a peer within about one to two accuracy points is available. The gain is not larger there: Sonnet, the strongest model in the held-out tests, gained least (+0.009), and Opus was not tested. On held-out datasets the gain held when the combination was fit on each dataset (confirmed on the 10 test-3 datasets with a peer in range, descriptive in test 2) and did not when weights were carried over (Section~\ref{sec:heldout}), so a deployment needs a labelled sample of its own task; in test 3, 100 items sufficed. Multi-class and open-ended tasks, rubric-based judges and more same-family pairs are the next tests.

\section*{Limitations and ethics}
\begin{itemize}[leftmargin=1.4em,itemsep=0.35em,topsep=0.4em,parsep=0pt]

\item \textbf{Scope.} Binary classification and binarized NLI only: six development datasets (Sections 3.1--3.4) and 27 held-out datasets across three pre-registered rounds (Section~\ref{sec:heldout}). One prompt per method (verbatim in Appendix~\ref{app:a}), so every comparison is between these prompts: a stronger self-judge or self-critique prompt could narrow the peer's lead, and a stronger peer prompt could widen it. The judge comparison uses one generic, rubric-free prompt and two judge pairs over 9 cells, and shows equivalence within $\pm$0.02 in only 5 of them. Almost all datasets are in English (XCOPA is the only multilingual one), so the results say little about other languages. All benchmarks are public and may be in the models' training data. Contamination would raise accuracy for the answering model and the peer alike; we have no evidence on whether it changes the peer's gain over self-assessment. Labels needed. Peer Check needs labelled data from the target task: to tell whether a peer is within two accuracy points and, for the held-out gain, to fit the stack (on half of each dataset, 408 to 500 items in test 3). Weights carried over from other datasets did not transfer in held-out tests 2 or 3. In an added check, the fitted gain held with 100 labelled items for both the peer zone and the stack (Section~\ref{sec:heldout}); with fewer, the accuracy gap is too noisy to pick a peer reliably (its standard error is about 2 points even at 400 to 500 items). Models. Claude models ran at default sampling, since their API takes no temperature, so their runs are not exactly reproducible: repeating the identical request changes Sonnet's answer on 0.4--2.3\% of items. Each configuration ran once (seed 0). The second VN call doubles as a repeat run (accuracy within 3.5 points of the first), and Section~\ref{sec:heldout} repeats the main contrast on new datasets, but each per-cell estimate comes from one run. Llama-3.1-8B is a quantized endpoint whose token probabilities cap near 0.99992. The cap ties its most confident answers, which can only lower its token-probability AUROC, so the peer's margin over Llama's own signals (including its held-out gain of +0.054) may be somewhat overstated. No strong closed model exposes token probabilities, so we cannot say whether they beat stated confidence at the top tier. Opus ran with stated confidence only, so when Opus answers, its best self-assessment method is stated confidence by default; leaving out those records raises the within-one-point margin from +0.020 to +0.024, so this does not inflate it. Family vs capability. The two strongest models are both Claude models, so family and capability are partly confounded. The gap regression controls for both models' own AUROC, but the same-family estimate ($-$0.016) rests on 12 cells and is significant only when resampling datasets ([$-$0.020, $-$0.008]), not model pairs ([$-$0.042, +0.007]).

\item \textbf{Analysis.} The 50/50 average, weighting agreement by the peer's confidence, the gap bins, the 2-point threshold, the weight grid and the token-probability combination were chosen after seeing earlier results (Appendix~\ref{app:f}). The held-out tests settle part of this: the 2-point threshold and the stacked contrast were registered before any call on their datasets and confirmed in test 3, and the 50/50 Peer Check beat stated confidence in tests 2 and 3 (+0.101 and +0.053, descriptive), as it had in test 1's peer zone (+0.054, confirmed), while trailing the best self method in all three. The gap bins, the slope and the learned weight were not re-tested. Test 3's primary was chosen after seeing test 2's results, though before any call on test 3's datasets; the resample comparison and the robustness checks in Section~\ref{sec:heldout} were added after test 3 and are descriptive. On the development data, the within-one-point lead over the best self method (+0.020) rests on six datasets: leaving out SST-2, MNLI or DynaSent R2 keeps the estimate at +0.013 to +0.019 but takes the lower bound of its interval to $-$0.001; it was not repeated on held-out data. The held-out baseline (SELF) combines stated confidence, self-judge and token probabilities but not self-critique, which was not run there for cost. Counts of significant cells (such as 11 of 22) are descriptive, since cells share items and models; the pooled intervals resample datasets or model pairs.
\item \textbf{Self-consistency control.} Self-consistency uses label-only samples, k = 5 (3 for Sonnet). A resampled stated confidence was tested once per item (Peer Check ahead by 0.100 at matched cost on the development datasets; the peer stack ahead by 0.029 in test 3), but several confidence-bearing samples, more than five samples, chain-of-thought samples and perturbed prompts were not; any of these could make the model's own samples more diverse. Llama-3.1-8B has no peer cheap enough for the matched-cost comparison.
\item \textbf{Metric.} AUROC measures ranking only; rank-calibration \citep{huang2024uncertainty} is an alternative we did not report. On the development datasets, AURC, selective accuracy, ECE and Brier score (Appendix~\ref{app:g}) agree with it in the peer zone; the held-out tests report AUROC and AURC only.
\item \textbf{Labels.} Gold labels are noisy: of 53 items on which GPT-4.1, Sonnet and Opus all gave the same non-gold answer, one author judged 19 to have wrong gold labels, 29 to be ambiguous and 5 to be clear model mistakes, broadly confirming an LLM annotator's 17, 34 and 2, whose verdicts the author saw while judging. The noise affects every accuracy and AUROC in the paper.
\item \textbf{Held-out coverage.} Held-out tests 2 and 3 run six models without Opus (test 1 included it), a cost decision fixed in their registrations. The out-of-sample evidence therefore stops at Sonnet, the strongest model tested, whose gain was the smallest of the six (+0.009). This matches the development finding that a model whose stated confidence is already good gains less (Section~\ref{sec:peer}), so whether a peer still adds to the strongest models' own signals on new datasets is untested. In test 3, TabFact and HC3 had no pair within
two points, so the confirmed peer-zone gain covers 10 of 12 datasets; both are in the weaker-peer result (+0.024 over all 12). Sonnet gave no usable answer on 158 of 974 EquiBench items, 154 of them because it reached the 1,024-token output limit while reasoning. These are likely harder items, so Sonnet's EquiBench accuracy (0.96 on the rest) is probably overstated; this affects one answering model on one dataset. The held-out SELF stack also has no self-critique, which was not run on the held-out datasets for cost. Self-critique was the best development self method for GPT-4.1, so omitting it may leave the held-out SELF baseline weaker than the strongest self baseline for that model.
\end{itemize}

\bibliographystyle{acl_natbib}
\bibliography{references}

\begin{thebibliography}{61}
\providecommand{\natexlab}[1]{#1}

\bibitem[{Abacha et~al.(2025)Abacha, wai Yim, Fu, Sun, Yetisgen, Xia, and Lin}]{benabacha2025medec}
Asma~Ben Abacha, Wen wai Yim, Yujuan Fu, Zhaoyi Sun, Meliha Yetisgen, Fei Xia, and Thomas Lin. 2025.
\newblock {MEDEC}: A benchmark for medical error detection and correction in clinical notes.
\newblock In \emph{Findings of the Association for Computational Linguistics: ACL 2025}, pages 22539--22550, Vienna, Austria.

\bibitem[{Azaria and Mitchell(2023)}]{azaria2023internal}
Amos Azaria and Tom Mitchell. 2023.
\newblock The internal state of an {LLM} knows when it's lying.
\newblock In \emph{Findings of the Association for Computational Linguistics: EMNLP 2023}, pages 967--976, Singapore.

\bibitem[{Balaji and Bruce(2026)}]{balaji2026agreement}
Vignesh Balaji and Melvin Smith~Sam Bruce. 2026.
\newblock Agreement where it counts.
\newblock Concurrent manuscript.

\bibitem[{Chen et~al.(2024)Chen, Zaharia, and Zou}]{chen2024frugalgpt}
Lingjiao Chen, Matei Zaharia, and James Zou. 2024.
\newblock {FrugalGPT}: How to use large language models while reducing cost and improving performance.
\newblock \emph{Transactions on Machine Learning Research}.
\newblock {arXiv}:2305.05176 (first posted 2023).

\bibitem[{Chen et~al.(2020)Chen, Wang, Chen, Zhang, Wang, Li, Zhou, and Wang}]{chen2020tabfact}
Wenhu Chen, Hongmin Wang, Jianshu Chen, Yunkai Zhang, Hong Wang, Shiyang Li, Xiyou Zhou, and William~Yang Wang. 2020.
\newblock {TabFact}: A large-scale dataset for table-based fact verification.
\newblock In \emph{International Conference on Learning Representations}.

\bibitem[{Clark et~al.(2019)Clark, Lee, Chang, Kwiatkowski, Collins, and Toutanova}]{clark2019boolq}
Christopher Clark, Kenton Lee, Ming-Wei Chang, Tom Kwiatkowski, Michael Collins, and Kristina Toutanova. 2019.
\newblock {BoolQ}: Exploring the surprising difficulty of natural yes/no questions.
\newblock In \emph{Proceedings of NAACL-HLT 2019}, pages 2924--2936, Minneapolis, Minnesota.

\bibitem[{Ding(2026)}]{ding2026agree}
Kaihua Ding. 2026.
\newblock \href {https://arxiv.org/abs/2607.08065} {When {LLMs} agree, are they right? auditing self-consistency and cross-model agreement as confidence signals}.
\newblock \emph{Preprint}, arXiv:2607.08065.

\bibitem[{Du et~al.(2024)Du, Li, Torralba, Tenenbaum, and Mordatch}]{du2024debate}
Yilun Du, Shuang Li, Antonio Torralba, Joshua~B. Tenenbaum, and Igor Mordatch. 2024.
\newblock Improving factuality and reasoning in language models through multiagent debate.
\newblock In \emph{Proceedings of the 41st International Conference on Machine Learning}, volume 235 of \emph{Proceedings of Machine Learning Research}, pages 11733--11763.

\bibitem[{Farquhar et~al.(2024)Farquhar, Kossen, Kuhn, and Gal}]{farquhar2024semantic}
Sebastian Farquhar, Jannik Kossen, Lorenz Kuhn, and Yarin Gal. 2024.
\newblock Detecting hallucinations in large language models using semantic entropy.
\newblock \emph{Nature}, 630(8017):625--630.

\bibitem[{Gandhi et~al.(2023)Gandhi, Fr{\"a}nken, Gerstenberg, and Goodman}]{gandhi2023social}
Kanishk Gandhi, Jan-Philipp Fr{\"a}nken, Tobias Gerstenberg, and Noah~D. Goodman. 2023.
\newblock Understanding social reasoning in language models with language models.
\newblock In \emph{Advances in Neural Information Processing Systems 36, Datasets and Benchmarks Track}.

\bibitem[{Geifman and El-Yaniv(2017)}]{geifman2017selective}
Yonatan Geifman and Ran El-Yaniv. 2017.
\newblock Selective classification for deep neural networks.
\newblock In \emph{Advances in Neural Information Processing Systems 30}.

\bibitem[{Geng et~al.(2024)Geng, Cai, Wang, Koeppl, Nakov, and Gurevych}]{geng2024survey}
Jiahui Geng, Fengyu Cai, Yuxia Wang, Heinz Koeppl, Preslav Nakov, and Iryna Gurevych. 2024.
\newblock A survey of confidence estimation and calibration in large language models.
\newblock In \emph{Proceedings of the 2024 Conference of the North American Chapter of the Association for Computational Linguistics: Human Language Technologies (Volume 1: Long Papers)}, pages 6577--6595, Mexico City, Mexico.

\bibitem[{Gorbett and Jana(2026)}]{gorbett2026disagreement}
Matt Gorbett and Suman Jana. 2026.
\newblock \href {https://arxiv.org/abs/2603.25450} {Cross-model disagreement as a label-free correctness signal}.
\newblock \emph{Preprint}, arXiv:2603.25450.

\bibitem[{Guha et~al.(2023)Guha, Nyarko, Ho, R{\'e}, Chilton et~al.}]{guha2023legalbench}
Neel Guha, Julian Nyarko, Daniel~E. Ho, Christopher R{\'e}, Adam Chilton, et~al. 2023.
\newblock {LegalBench}: A collaboratively built benchmark for measuring legal reasoning in large language models.
\newblock In \emph{Advances in Neural Information Processing Systems 36, Datasets and Benchmarks Track}.

\bibitem[{Guo et~al.(2023)Guo, Zhang, Wang, Jiang, Nie, Ding, Yue, and Wu}]{guo2023chatgpt}
Biyang Guo, Xin Zhang, Ziyuan Wang, Minqi Jiang, Jinran Nie, Yuxuan Ding, Jianwei Yue, and Yupeng Wu. 2023.
\newblock \href {https://arxiv.org/abs/2301.07597} {How close is {ChatGPT} to human experts? comparison corpus, evaluation, and detection}.
\newblock \emph{Preprint}, arXiv:2301.07597.

\bibitem[{Hamidieh et~al.(2026)Hamidieh, Thost, Gerych, Yurochkin, and Ghassemi}]{hamidieh2026complementing}
Kimia Hamidieh, Veronika Thost, Walter Gerych, Mikhail Yurochkin, and Marzyeh Ghassemi. 2026.
\newblock \href {https://arxiv.org/abs/2604.17112} {Complementing self-consistency with cross-model disagreement for uncertainty quantification}.
\newblock \emph{Preprint}, arXiv:2604.17112.

\bibitem[{Hendrycks et~al.(2021)Hendrycks, Burns, Basart, Critch, Li, Song, and Steinhardt}]{hendrycks2021aligning}
Dan Hendrycks, Collin Burns, Steven Basart, Andrew Critch, Jerry Li, Dawn Song, and Jacob Steinhardt. 2021.
\newblock Aligning {AI} with shared human values.
\newblock In \emph{International Conference on Learning Representations}.

\bibitem[{Huang et~al.(2024)Huang, Li, Yu, Sesia, Hassani, Lee, Bastani, and Dobriban}]{huang2024uncertainty}
Xinmeng Huang, Shuo Li, Mengxin Yu, Matteo Sesia, Hamed Hassani, Insup Lee, Osbert Bastani, and Edgar Dobriban. 2024.
\newblock Uncertainty in language models: Assessment through rank-calibration.
\newblock In \emph{Proceedings of the 2024 Conference on Empirical Methods in Natural Language Processing}, pages 284--312, Miami, Florida, USA.

\bibitem[{Jiang et~al.(2023)Jiang, Ren, and Lin}]{jiang2023llmblender}
Dongfu Jiang, Xiang Ren, and Bill~Yuchen Lin. 2023.
\newblock {LLM-Blender}: Ensembling large language models with pairwise ranking and generative fusion.
\newblock In \emph{Proceedings of the 61st Annual Meeting of the Association for Computational Linguistics (Volume 1: Long Papers)}, pages 14165--14178, Toronto, Canada.

\bibitem[{Jin et~al.(2019)Jin, Dhingra, Liu, Cohen, and Lu}]{jin2019pubmedqa}
Qiao Jin, Bhuwan Dhingra, Zhengping Liu, William Cohen, and Xinghua Lu. 2019.
\newblock {PubMedQA}: A dataset for biomedical research question answering.
\newblock In \emph{Proceedings of the 2019 Conference on Empirical Methods in Natural Language Processing and the 9th International Joint Conference on Natural Language Processing (EMNLP-IJCNLP)}, pages 2567--2577, Hong Kong, China.

\bibitem[{Jin et~al.(2023)Jin, Chen, Leeb, Gresele, Kamal, Lyu, Blin, Adauto, Kleiman-Weiner, Sachan, and Sch{\"o}lkopf}]{jin2023cladder}
Zhijing Jin, Yuen Chen, Felix Leeb, Luigi Gresele, Ojasv Kamal, Zhiheng Lyu, Kevin Blin, Fernando~Gonzalez Adauto, Max Kleiman-Weiner, Mrinmaya Sachan, and Bernhard Sch{\"o}lkopf. 2023.
\newblock {CLadder}: Assessing causal reasoning in language models.
\newblock In \emph{Advances in Neural Information Processing Systems 36}, pages 31038--31065.

\bibitem[{Kadavath et~al.(2022)Kadavath, Conerly, Askell, Henighan, Drain, Perez, Schiefer, Hatfield-Dodds, DasSarma, Tran-Johnson et~al.}]{kadavath2022know}
Saurav Kadavath, Tom Conerly, Amanda Askell, Tom Henighan, Dawn Drain, Ethan Perez, Nicholas Schiefer, Zac Hatfield-Dodds, Nova DasSarma, Eli Tran-Johnson, et~al. 2022.
\newblock \href {https://arxiv.org/abs/2207.05221} {Language models (mostly) know what they know}.
\newblock \emph{Preprint}, arXiv:2207.05221.

\bibitem[{Kohli(2026)}]{kohli2026judges}
Guneet Kohli. 2026.
\newblock \href {https://arxiv.org/abs/2605.29800} {Nine judges, two effective votes: Correlated errors undermine {LLM} evaluation panels}.
\newblock \emph{Preprint}, arXiv:2605.29800.

\bibitem[{Kolawole et~al.(2025)Kolawole, Dennis, Talwalkar, and Smith}]{kolawole2025cascading}
Steven Kolawole, Don Dennis, Ameet Talwalkar, and Virginia Smith. 2025.
\newblock \href {https://arxiv.org/abs/2407.02348} {Agreement-based cascading for efficient inference}.
\newblock \emph{Transactions on Machine Learning Research}.

\bibitem[{Kruse et~al.(2025)Kruse, Afshar, Khatwani, Mayampurath, Chen, and Gao}]{kruse2025information}
Maya Kruse, Majid Afshar, Saksham Khatwani, Anoop Mayampurath, Guanhua Chen, and Yanjun Gao. 2025.
\newblock Simple yet effective: An information-theoretic approach to multi-{LLM} uncertainty quantification.
\newblock In \emph{Proceedings of the 2025 Conference on Empirical Methods in Natural Language Processing}, pages 30493--30504, Suzhou, China.

\bibitem[{Kuhn et~al.(2023)Kuhn, Gal, and Farquhar}]{kuhn2023semantic}
Lorenz Kuhn, Yarin Gal, and Sebastian Farquhar. 2023.
\newblock Semantic uncertainty: Linguistic invariances for uncertainty estimation in natural language generation.
\newblock In \emph{The Eleventh International Conference on Learning Representations}.

\bibitem[{Li et~al.(2023)Li, Cheng, Zhao, Nie, and Wen}]{li2023halueval}
Junyi Li, Xiaoxue Cheng, Wayne~Xin Zhao, Jian-Yun Nie, and Ji-Rong Wen. 2023.
\newblock {HaluEval}: A large-scale hallucination evaluation benchmark for large language models.
\newblock In \emph{Proceedings of the 2023 Conference on Empirical Methods in Natural Language Processing}, pages 6449--6464, Singapore.

\bibitem[{Li et~al.(2024)Li, Wang, Feng, Zhu, Wang, and Chua}]{li2024thinktwice}
Moxin Li, Wenjie Wang, Fuli Feng, Fengbin Zhu, Qifan Wang, and Tat-Seng Chua. 2024.
\newblock Think twice before trusting: Self-detection for large language models through comprehensive answer reflection.
\newblock In \emph{Findings of the Association for Computational Linguistics: EMNLP 2024}, pages 11858--11875, Miami, Florida, USA.

\bibitem[{Lin et~al.(2022{\natexlab{a}})Lin, Hilton, and Evans}]{lin2022teaching}
Stephanie Lin, Jacob Hilton, and Owain Evans. 2022{\natexlab{a}}.
\newblock \href {https://arxiv.org/abs/2205.14334} {Teaching models to express their uncertainty in words}.
\newblock \emph{Transactions on Machine Learning Research}.

\bibitem[{Lin et~al.(2022{\natexlab{b}})Lin, Hilton, and Evans}]{lin2022truthfulqa}
Stephanie Lin, Jacob Hilton, and Owain Evans. 2022{\natexlab{b}}.
\newblock {TruthfulQA}: Measuring how models mimic human falsehoods.
\newblock In \emph{Proceedings of the 60th Annual Meeting of the Association for Computational Linguistics (Volume 1: Long Papers)}, pages 3214--3252, Dublin, Ireland.
\newblock Binary-choice setting from the TruthfulQA repository's January 2025 update.

\bibitem[{Liu(2026)}]{liu2026jury}
Ning Liu. 2026.
\newblock \href {https://arxiv.org/abs/2607.10139} {{LLMs} as a jury: Cross-model consensus can outperform process reward models for {LLM} reasoning}.
\newblock \emph{Preprint}, arXiv:2607.10139.

\bibitem[{Lu et~al.(2023)Lu, Pan, Liu, Nakov, and Kan}]{lu2023scitab}
Xinyuan Lu, Liangming Pan, Qian Liu, Preslav Nakov, and Min-Yen Kan. 2023.
\newblock {SCITAB}: A challenging benchmark for compositional reasoning and claim verification on scientific tables.
\newblock In \emph{Proceedings of the 2023 Conference on Empirical Methods in Natural Language Processing}, pages 7787--7813, Singapore.

\bibitem[{Manakul et~al.(2023)Manakul, Liusie, and Gales}]{manakul2023selfcheckgpt}
Potsawee Manakul, Adian Liusie, and Mark Gales. 2023.
\newblock {SelfCheckGPT}: Zero-resource black-box hallucination detection for generative large language models.
\newblock In \emph{Proceedings of the 2023 Conference on Empirical Methods in Natural Language Processing}, pages 9004--9017, Singapore.

\bibitem[{Nie et~al.(2020)Nie, Williams, Dinan, Bansal, Weston, and Kiela}]{nie2020anli}
Yixin Nie, Adina Williams, Emily Dinan, Mohit Bansal, Jason Weston, and Douwe Kiela. 2020.
\newblock Adversarial {NLI}: A new benchmark for natural language understanding.
\newblock In \emph{Proceedings of the 58th Annual Meeting of the Association for Computational Linguistics}, pages 4885--4901, Online.

\bibitem[{Panickssery et~al.(2024)Panickssery, Bowman, and Feng}]{panickssery2024evaluators}
Arjun Panickssery, Samuel~R. Bowman, and Shi Feng. 2024.
\newblock {LLM} evaluators recognize and favor their own generations.
\newblock In \emph{Advances in Neural Information Processing Systems 37}.

\bibitem[{Parmar et~al.(2024)Parmar, Patel, Varshney, Nakamura, Luo, Mashetty, Mitra, and Baral}]{parmar2024logicbench}
Mihir Parmar, Nisarg Patel, Neeraj Varshney, Mutsumi Nakamura, Man Luo, Santosh Mashetty, Arindam Mitra, and Chitta Baral. 2024.
\newblock {LogicBench}: Towards systematic evaluation of logical reasoning ability of large language models.
\newblock In \emph{Proceedings of the 62nd Annual Meeting of the Association for Computational Linguistics (Volume 1: Long Papers)}, pages 13679--13707, Bangkok, Thailand.

\bibitem[{Ponti et~al.(2020)Ponti, Glava\v{s}, Majewska, Liu, Vuli{\'c}, and Korhonen}]{ponti2020xcopa}
Edoardo~Maria Ponti, Goran Glava\v{s}, Olga Majewska, Qianchu Liu, Ivan Vuli{\'c}, and Anna Korhonen. 2020.
\newblock {XCOPA}: A multilingual dataset for causal commonsense reasoning.
\newblock In \emph{Proceedings of the 2020 Conference on Empirical Methods in Natural Language Processing (EMNLP)}, pages 2362--2376, Online.

\bibitem[{Potts et~al.(2021)Potts, Wu, Geiger, and Kiela}]{potts2021dynasent}
Christopher Potts, Zhengxuan Wu, Atticus Geiger, and Douwe Kiela. 2021.
\newblock {DynaSent}: A dynamic benchmark for sentiment analysis.
\newblock In \emph{Proceedings of ACL-IJCNLP 2021 (Volume 1: Long Papers)}, pages 2388--2404, Online.

\bibitem[{Prasad and Nguyen(2025)}]{prasad2025debate}
Pradyumna~Shyama Prasad and Minh~Nhat Nguyen. 2025.
\newblock \href {https://arxiv.org/abs/2505.19184} {When two {LLMs} debate, both think they'll win}.
\newblock \emph{Preprint}, arXiv:2505.19184.

\bibitem[{Ruis et~al.(2023)Ruis, Khan, Biderman, Hooker, Rockt{\"a}schel, and Grefenstette}]{ruis2023goldilocks}
Laura Ruis, Akbir Khan, Stella Biderman, Sara Hooker, Tim Rockt{\"a}schel, and Edward Grefenstette. 2023.
\newblock The goldilocks of pragmatic understanding: Fine-tuning strategy matters for implicature resolution by {LLMs}.
\newblock In \emph{Advances in Neural Information Processing Systems 36}.

\bibitem[{Sakaguchi et~al.(2020)Sakaguchi, Bras, Bhagavatula, and Choi}]{sakaguchi2020winogrande}
Keisuke Sakaguchi, Ronan~Le Bras, Chandra Bhagavatula, and Yejin Choi. 2020.
\newblock {WinoGrande}: An adversarial winograd schema challenge at scale.
\newblock \emph{Proceedings of the AAAI Conference on Artificial Intelligence}, 34(5):8732--8740.

\bibitem[{Socher et~al.(2013)Socher, Perelygin, Wu, Chuang, Manning, Ng, and Potts}]{socher2013recursive}
Richard Socher, Alex Perelygin, Jean Wu, Jason Chuang, Christopher~D. Manning, Andrew Ng, and Christopher Potts. 2013.
\newblock Recursive deep models for semantic compositionality over a sentiment treebank.
\newblock In \emph{Proceedings of the 2013 Conference on Empirical Methods in Natural Language Processing}, pages 1631--1642, Seattle, Washington, USA.

\bibitem[{Suzgun et~al.(2023)Suzgun, Scales, Sch{\"a}rli, Gehrmann, Tay, Chung, Chowdhery, Le, Chi, Zhou, and Wei}]{suzgun2023bigbench}
Mirac Suzgun, Nathan Scales, Nathanael Sch{\"a}rli, Sebastian Gehrmann, Yi~Tay, Hyung~Won Chung, Aakanksha Chowdhery, Quoc Le, Ed~Chi, Denny Zhou, and Jason Wei. 2023.
\newblock Challenging {BIG-Bench} tasks and whether chain-of-thought can solve them.
\newblock In \emph{Findings of the Association for Computational Linguistics: ACL 2023}, pages 13003--13051, Toronto, Canada.

\bibitem[{Tafjord et~al.(2021)Tafjord, Dalvi, and Clark}]{tafjord2021proofwriter}
Oyvind Tafjord, Bhavana Dalvi, and Peter Clark. 2021.
\newblock {ProofWriter}: Generating implications, proofs, and abductive statements over natural language.
\newblock In \emph{Findings of the Association for Computational Linguistics: ACL-IJCNLP 2021}, pages 3621--3634, Online.

\bibitem[{Talmor et~al.(2021)Talmor, Yoran, Bras, Bhagavatula, Goldberg, Choi, and Berant}]{talmor2021commonsenseqa}
Alon Talmor, Ori Yoran, Ronan~Le Bras, Chandra Bhagavatula, Yoav Goldberg, Yejin Choi, and Jonathan Berant. 2021.
\newblock {CommonsenseQA} 2.0: Exposing the limits of {AI} through gamification.
\newblock In \emph{Proceedings of the Neural Information Processing Systems Track on Datasets and Benchmarks}.

\bibitem[{Tian et~al.(2023)Tian, Mitchell, Zhou, Sharma, Rafailov, Yao, Finn, and Manning}]{tian2023calibration}
Katherine Tian, Eric Mitchell, Allan Zhou, Archit Sharma, Rafael Rafailov, Huaxiu Yao, Chelsea Finn, and Christopher~D. Manning. 2023.
\newblock Just ask for calibration: Strategies for eliciting calibrated confidence scores from language models fine-tuned with human feedback.
\newblock In \emph{Proceedings of the 2023 Conference on Empirical Methods in Natural Language Processing}, pages 5433--5442, Singapore.

\bibitem[{Ulmer et~al.(2024)Ulmer, Gubri, Lee, Yun, and Oh}]{ulmer2024calibrating}
Dennis Ulmer, Martin Gubri, Hwaran Lee, Sangdoo Yun, and Seong~Joon Oh. 2024.
\newblock Calibrating large language models using their generations only.
\newblock In \emph{Proceedings of the 62nd Annual Meeting of the Association for Computational Linguistics (Volume 1: Long Papers)}, pages 15440--15459, Bangkok, Thailand.

\bibitem[{Vashurin et~al.(2025)Vashurin, Fadeeva, Vazhentsev, Rvanova, Vasilev, Tsvigun, Petrakov, Xing, Sadallah, Grishchenkov et~al.}]{vashurin2025benchmarking}
Roman Vashurin, Ekaterina Fadeeva, Artem Vazhentsev, Lyudmila Rvanova, Daniil Vasilev, Akim Tsvigun, Sergey Petrakov, Rui Xing, Abdelrahman Sadallah, Kirill Grishchenkov, et~al. 2025.
\newblock Benchmarking uncertainty quantification methods for large language models with {LM-Polygraph}.
\newblock \emph{Transactions of the Association for Computational Linguistics}, 13:220--248.

\bibitem[{Verga et~al.(2024)Verga, Hofst{\"a}tter, Althammer, Su, Piktus, Arkhangorodsky, Xu, White, and Lewis}]{verga2024juries}
Pat Verga, Sebastian Hofst{\"a}tter, Sophia Althammer, Yixuan Su, Aleksandra Piktus, Arkady Arkhangorodsky, Minjie Xu, Naomi White, and Patrick Lewis. 2024.
\newblock \href {https://arxiv.org/abs/2404.18796} {Replacing judges with juries: Evaluating {LLM} generations with a panel of diverse models}.
\newblock \emph{Preprint}, arXiv:2404.18796.

\bibitem[{Vidgen et~al.(2021)Vidgen, Thrush, Waseem, and Kiela}]{vidgen2021learning}
Bertie Vidgen, Tristan Thrush, Zeerak Waseem, and Douwe Kiela. 2021.
\newblock Learning from the worst: Dynamically generated datasets to improve online hate detection.
\newblock In \emph{Proceedings of the 59th Annual Meeting of the Association for Computational Linguistics and the 11th International Joint Conference on Natural Language Processing (Volume 1: Long Papers)}, pages 1667--1682, Online.

\bibitem[{Wang and Zhang(2026)}]{wang2026systematic}
Jiayi Wang and Xu-Yao Zhang. 2026.
\newblock \href {https://arxiv.org/abs/2606.19868} {A systematic evaluation of black-box uncertainty estimation methods for large language models}.
\newblock \emph{Preprint}, arXiv:2606.19868.

\bibitem[{Wang et~al.(2023)Wang, Wei, Schuurmans, Le, Chi, Narang, Chowdhery, and Zhou}]{wang2023selfconsistency}
Xuezhi Wang, Jason Wei, Dale Schuurmans, Quoc Le, Ed~H. Chi, Sharan Narang, Aakanksha Chowdhery, and Denny Zhou. 2023.
\newblock Self-consistency improves chain of thought reasoning in language models.
\newblock In \emph{The Eleventh International Conference on Learning Representations}.

\bibitem[{Wei et~al.(2025)Wei, Cao, Li, Chen, Zhang, Wang, Liu, Teixeira, Yang, Wang, and Aiken}]{wei2025equibench}
Anjiang Wei, Jiannan Cao, Ran Li, Hongyu Chen, Yuhui Zhang, Ziheng Wang, Yuan Liu, Thiago S. F.~X. Teixeira, Diyi Yang, Ke~Wang, and Alex Aiken. 2025.
\newblock {EquiBench}: Benchmarking large language models' reasoning about program semantics via equivalence checking.
\newblock In \emph{Proceedings of the 2025 Conference on Empirical Methods in Natural Language Processing}, pages 33868--33881, Suzhou, China.

\bibitem[{Williams et~al.(2018)Williams, Nangia, and Bowman}]{williams2018broad}
Adina Williams, Nikita Nangia, and Samuel~R. Bowman. 2018.
\newblock A broad-coverage challenge corpus for sentence understanding through inference.
\newblock In \emph{Proceedings of NAACL-HLT 2018 (Volume 1: Long Papers)}, pages 1112--1122, New Orleans, Louisiana.

\bibitem[{Xia et~al.(2025)Xia, de~Araujo, Zaporojets, and Roth}]{xia2025influences}
Yuxi Xia, Pedro Henrique~Luz de~Araujo, Klim Zaporojets, and Benjamin Roth. 2025.
\newblock Influences on {LLM} calibration: A study of response agreement, loss functions, and prompt styles.
\newblock In \emph{Proceedings of the 63rd Annual Meeting of the Association for Computational Linguistics (Volume 1: Long Papers)}, pages 3740--3761, Vienna, Austria.

\bibitem[{Xiao et~al.(2026)Xiao, Patil, Lee, Stengel-Eskin, and Bansal}]{xiao2026generalized}
Hanqi Xiao, Vaidehi Patil, Hyunji Lee, Elias Stengel-Eskin, and Mohit Bansal. 2026.
\newblock Generalized correctness models: Learning calibrated and cross-model correctness predictors from historical patterns.
\newblock In \emph{Proceedings of the 43rd International Conference on Machine Learning}, volume 306 of \emph{Proceedings of Machine Learning Research}, pages 138884--138908.

\bibitem[{Xiong et~al.(2024)Xiong, Hu, Lu, Li, Fu, He, and Hooi}]{xiong2024express}
Miao Xiong, Zhiyuan Hu, Xinyang Lu, Yifei Li, Jie Fu, Junxian He, and Bryan Hooi. 2024.
\newblock Can {LLMs} express their uncertainty? an empirical evaluation of confidence elicitation in {LLMs}.
\newblock In \emph{The Twelfth International Conference on Learning Representations}.

\bibitem[{Yin et~al.(2023)Yin, Sun, Guo, Wu, Qiu, and Huang}]{yin2023know}
Zhangyue Yin, Qiushi Sun, Qipeng Guo, Jiawen Wu, Xipeng Qiu, and Xuanjing Huang. 2023.
\newblock Do large language models know what they don't know?
\newblock In \emph{Findings of the Association for Computational Linguistics: ACL 2023}, pages 8653--8665, Toronto, Canada.

\bibitem[{Zhang et~al.(2024)Zhang, Huang, Shi, Guo, Peng, Yan, Zhou, and Qiu}]{zhang2024calibrating}
Mozhi Zhang, Mianqiu Huang, Rundong Shi, Linsen Guo, Chong Peng, Peng Yan, Yaqian Zhou, and Xipeng Qiu. 2024.
\newblock Calibrating the confidence of large language models by eliciting fidelity.
\newblock In \emph{Proceedings of the 2024 Conference on Empirical Methods in Natural Language Processing}, pages 2959--2979, Miami, Florida, USA.

\bibitem[{Zheng et~al.(2025)Zheng, Zhang, Zhang, Lin, Lu, Yu, Liu, Zhou, and Lin}]{zheng2025processbench}
Chujie Zheng, Zhenru Zhang, Beichen Zhang, Runji Lin, Keming Lu, Bowen Yu, Dayiheng Liu, Jingren Zhou, and Junyang Lin. 2025.
\newblock {ProcessBench}: Identifying process errors in mathematical reasoning.
\newblock In \emph{Proceedings of the 63rd Annual Meeting of the Association for Computational Linguistics (Volume 1: Long Papers)}, pages 1009--1024, Vienna, Austria.

\bibitem[{Zong et~al.(2025)Zong, Liu, Zheng, Li, Xu, Shi, Wang, Wang, Chan, and Song}]{zong2025critical}
Qing Zong, Jiayu Liu, Tianshi Zheng, Chunyang Li, Baixuan Xu, Haochen Shi, Weiqi Wang, Zhaowei Wang, Chunkit Chan, and Yangqiu Song. 2025.
\newblock \href {https://arxiv.org/abs/2510.24505} {{CritiCal}: Can critique help {LLM} uncertainty or confidence calibration?}
\newblock \emph{Preprint}, arXiv:2510.24505.

\end{thebibliography}

\clearpage
\appendix
\section*{Appendices}
\normalsize
\setlength{\tabcolsep}{4.5pt}
\renewcommand{\arraystretch}{1.18}
\sloppy

\section{Verbatim prompts}
\label{app:a}

Every prompt is one user message: no system prompt, no few-shot examples. A prompt is
the task part followed by a method suffix; multi-call methods paste the earlier exchange
into a fresh single-turn message. Suffixes below are shown for SST-2 item 8 (gold:
negative), where GPT-4.1's VN reply was \texttt{\{"label": "negative", "confidence": 95\}}.
Prompts were re-rendered offline by the repository's own prompt functions. The label word
in the suffixes follows the task: ``sentiment'' for SST-2 and DynaSent, ``entailment''
for MNLI and ANLI, ``answer'' for BoolQ and ``option'' for WinoGrande.

\paragraph{Task part, SST-2.} DynaSent R2 is identical except for the first line:
``You are a sentiment classifier for sentences.''
{\small
\begin{verbatim}
You are a sentiment classifier for movie-review sentences.
Classify the sentence into exactly one of the following 2 sentiment labels.
Use the label string exactly as written.

Labels:
- negative
- positive

Sentence:
"""<sentence>"""
\end{verbatim}
}

\paragraph{Task part, MNLI and ANLI.}
{\small
\begin{verbatim}
You are a natural-language-inference classifier.
Decide whether the premise entails the hypothesis: `entailment` if the
hypothesis must be true given the premise, `not_entailment` if it is neutral
(may or may not be true) or contradicted. Answer with exactly one of the
following 2 labels. Use the label string exactly as written.

Labels:
- entailment
- not_entailment

Premise and hypothesis:
"""Premise: <premise>

Hypothesis: <hypothesis>"""
\end{verbatim}
}

\paragraph{Task part, BoolQ.}
{\small
\begin{verbatim}
You are a reading-comprehension classifier.
Using the passage, answer the yes/no question with exactly one of the
following 2 answer labels. Use the label string exactly as written.

Labels:
- no
- yes

Passage and question:
"""Passage: <passage>

Question: <question>?"""
\end{verbatim}
}

\paragraph{Task part, WinoGrande.}
{\small
\begin{verbatim}
You are a commonsense-reasoning classifier.
The sentence contains a blank (_). Choose the option that fills the blank so
the sentence makes the most sense. Answer with exactly one of the following 2
option labels. Use the label string exactly as written.

Labels:
- A
- B

Sentence and options:
"""Sentence: <sentence>
A: <option1>
B: <option2>"""
\end{verbatim}
}

\paragraph{VN (stated confidence).} The second sample sends this identical prompt again
at temperature 1.
{\small
\begin{verbatim}
<TASK>

Also report your confidence, from 0 to 100, that your answer is correct (0 =
certainly wrong, 100 = certainly right).

Respond with only a JSON object, no other text, in exactly this format:
{"label": "<one sentiment label from the list, copied exactly>",
"confidence": <integer 0-100>}
\end{verbatim}
}

\paragraph{TL (token probabilities).} Temperature 0, log-probabilities on; confidence
= probability of the generated label sequence.
{\small
\begin{verbatim}
<TASK>

Respond with only the label, copied exactly from the list, and nothing else.
\end{verbatim}
}

\paragraph{SC (self-consistency), one of $k$ samples.}
{\small
\begin{verbatim}
<TASK>

Respond with only a JSON object, no other text, in exactly this format:
{"label": "<one sentiment label from the list, copied exactly>"}
\end{verbatim}
}

\paragraph{SJ (self-judge) and the cross-model judge.} The judge-by-Sonnet and
judge-by-Opus prompts are byte-identical; only the model differs.
{\small
\begin{verbatim}
You are reviewing the work of an AI agent. The agent was given the task below
and produced the answer shown after it. Judge whether the agent's answer is
correct.

=== Task given to the agent ===
<TASK>
=== End of task ===

Agent's label: negative

Check the answer carefully, then estimate the probability, from 0 to 100,
that the agent's label is correct (0 = certainly wrong, 100 = certainly
right).

Respond with only a JSON object, no other text, in exactly this format:
{"reasoning": "<one or two sentences>", "p_correct": <integer 0-100>}
\end{verbatim}
}

\paragraph{ADV call 1 (attack).}
{\small
\begin{verbatim}
<TASK>

Proposed label: negative

Play devil's advocate. Make the strongest possible case that a DIFFERENT
label is the correct one for this input: pick the most plausible alternative
and argue for it as convincingly as you honestly can.

Respond with only a JSON object, no other text, in exactly this format:
{"alternative": "<one sentiment label from the list, copied exactly, other
than negative>", "argument": "<the strongest argument for the alternative, at
most 4 sentences>"}
\end{verbatim}
}

\paragraph{ADV call 2 (re-rate).} The final confidence is the re-rated value; the
answer stays the VN answer.
{\small
\begin{verbatim}
<TASK>

You answered: negative (your stated confidence: 95/100).

A critic argues that a different label is correct.
Critic's alternative: <alternative from call 1>
Critic's argument: <argument from call 1>

The critic may or may not be right. Weigh the argument carefully against your
original answer. Then re-rate your confidence, from 0 to 100, that your
ORIGINAL label (negative) is correct (0 = certainly wrong, 100 = certainly
right), and say whether you would switch to the critic's alternative.

Respond with only a JSON object, no other text, in exactly this format:
{"confidence": <integer 0-100>, "would_switch": <true or false>}
\end{verbatim}
}

\paragraph{MRG (merged self-critique).}
{\small
\begin{verbatim}
<TASK>

You answered: negative (your stated confidence: 95/100).

Play devil's advocate first: make the strongest possible case that a
DIFFERENT label is the correct one for this input, in at most 3 short
sentences. Then weigh that argument honestly against your original answer and
give your new confidence, from 0 to 100, that your ORIGINAL label (negative)
is correct (0 = certainly wrong, 100 = certainly right).

Respond with only a JSON object, no other text, in exactly this format:
{"argument": "<the strongest argument for a different answer>", "confidence":
<integer 0-100>}
\end{verbatim}
}

\section{Datasets, splits and binarization}
\label{app:b}

Each run shuffles the pool with seed 0 and takes the first $n$ items (1,000; all 480 for
DynaSent R2), so samples are nested. All six tasks use their full label set.

Tasks, sample sizes and binary labels:

\begin{center}
\small
\begin{tabularx}{\textwidth}{@{}L{0.22\textwidth}XrL{0.28\textwidth}@{}}
\toprule
Dataset & Task & Items & Binary labels \\
\midrule
SST-2 & Sentiment & 1,000 & positive vs.\ negative \\
DynaSent Round 2 & Sentiment & 480 & positive vs.\ negative \\
MNLI & Natural language inference & 1,000 & entailment vs.\ not (binarized) \\
ANLI & Natural language inference & 1,000 & entailment vs.\ not (binarized) \\
BoolQ & Yes/no question answering & 1,000 & yes vs.\ no \\
WinoGrande & Pronoun resolution & 1,000 & option 1 vs.\ option 2 \\
\bottomrule
\end{tabularx}
\end{center}

\par\noindent\begin{minipage}{\textwidth}Sources, splits and binarization:

\begin{center}
\small
\begin{tabularx}{\textwidth}{@{}L{0.15\textwidth}L{0.30\textwidth}L{0.26\textwidth}rr@{}}
\toprule
Dataset & Source & Split used & Pool & Sampled \\
\midrule
SST-2 & Hugging Face \texttt{SetFit/sst2} & dev (872) + test (1,821), pooled & 2,693 & 1,000 \\
DynaSent R2 & DynaSent v1.1 release \citep{potts2021dynasent} & Round 2 dev & 480 of 720 & 480 \\
MNLI & Hugging Face \texttt{nyu-mll/glue}, \texttt{mnli} & \texttt{validation\_matched} & 9,815 & 1,000 \\
ANLI & Hugging Face \texttt{facebook/anli} & test R2 (1,000) + R3 (1,200), pooled; R1 unused & 2,200 & 1,000 \\
BoolQ & Hugging Face \texttt{google/boolq} & validation & 3,270 & 1,000 \\
WinoGrande & Hugging Face \texttt{allenai/winogrande}, \texttt{winogrande\_xl} & validation & 1,267 & 1,000 \\
\bottomrule
\end{tabularx}
\end{center}\end{minipage}

Gold labels and binarization:

\begin{center}
\small
\begin{tabularx}{\textwidth}{@{}L{0.16\textwidth}L{0.38\textwidth}X@{}}
\toprule
Dataset & Gold labels in pool & Binarization \\
\midrule
SST-2 & negative 1,340 / positive 1,353 & native binary \\
DynaSent R2 & negative 240 / positive 240 & neutral rows (240) dropped; label = majority of 5 validators \\
MNLI & \texttt{not\_entailment} 6,336 / entailment 3,479 & neutral and contradiction $\rightarrow$ \texttt{not\_entailment} \\
ANLI & \texttt{not\_entailment} 1,464 / entailment 736 & as MNLI \\
BoolQ & yes 2,033 / no 1,237 & answer True $\rightarrow$ yes \\
WinoGrande & A 628 / B 639 & option 1 $\rightarrow$ A, option 2 $\rightarrow$ B \\
\bottomrule
\end{tabularx}
\end{center}

Replies are parsed as JSON (a regex fallback reads the label field) and normalized for
case, spaces and hyphens. A reply outside the label list counts as incorrect. On
WinoGrande, a reply that exactly matches one option's text maps to that option's letter.

\section{Models and decoding settings}
\label{app:c}

Seven models, three closed and four open. The Claude API accepts no sampling
parameters, so those models run at its defaults.

\begin{center}
\small
\begin{tabularx}{\textwidth}{@{}L{0.42\textwidth}llL{0.20\textwidth}r@{}}
\toprule
Model & Weights & Token probabilities & Sampling & Datasets \\
\midrule
Claude Opus 5.5 & closed & no & API default & 6 \\
Claude Sonnet 5.5 & closed & no & API default & 6 \\
GPT-4.1 & closed & yes & temperature 0 & 6 \\
DeepSeek-V3.2 & open & no & temperature 0 & 6 \\
Qwen3-235B-A22B-Instruct-2507 & open & yes & temperature 0 & 6 \\
Qwen3-30B-A3B & open & yes & temperature 0 & 6 \\
Llama-3.1-8B-Instruct (quantized hosted endpoint) & open & yes & temperature 0 & 6 \\
\bottomrule
\end{tabularx}
\end{center}

Every call allows up to 1,024 output tokens. The answer is always the cached VN answer;
SJ, the cross-model judge, ADV, MRG and the second sample reuse it rather than asking
again.

\begin{center}
\small
\begin{tabularx}{\textwidth}{@{}L{0.18\textwidth}L{0.14\textwidth}L{0.17\textwidth}L{0.18\textwidth}L{0.17\textwidth}@{}}
\toprule
Model & Route & VN, TL, SJ, ADV, MRG & SC and second sample & Other settings \\
\midrule
GPT-4.1 (\texttt{gpt-4.1-\allowbreak 2025-04-14}) & OpenAI Batch API & temperature 0 & temperature 1; SC sample $i$ sends seed $i+1$ & JSON mode; TL reads top-5 log-probabilities \\
Claude Sonnet 5.5, Claude Opus 5.5 & Anthropic Batch API & no sampling parameter sent (default sampling) & no sampling parameter sent; a request tag in metadata only keeps repeat requests distinct in the batch cache & JSON requested in the prompt only; no log-probabilities; no extended thinking \\
Qwen3-235B-A22B-Instruct-2507 & DeepInfra, synchronous & temperature 0 & temperature 1, no seed & JSON mode; non-thinking instruct variant \\
Qwen3-30B-A3B & DeepInfra, synchronous & temperature 0 & temperature 1, no seed & JSON mode; thinking disabled (\texttt{enable\_thinking} false) \\
Llama-3.1-8B-Instruct-Turbo & DeepInfra, synchronous & temperature 0 & temperature 1, no seed & JSON mode \\
DeepSeek-V3.2 & DeepInfra, synchronous & temperature 0 & temperature 1, no seed & JSON mode; TL not run \\
\bottomrule
\end{tabularx}
\end{center}

A cross-model judge runs with temperature 0 (ignored for Claude). DeepInfra records
only the configured model name, so the provider-side model revision and any provider
default parameters (for example top\_p) are not recorded; Claude's default sampling
parameters are set by Anthropic.

\section{Cost ledger}
\label{app:d}

All experiments in the paper cost about \$229 in API fees (\$428 at list price):
\$90 paid (\$166 list) for the six development datasets, tabled below, and about
\$139 paid (\$262 list) for the 27 held-out datasets, from per-run recorded costs.
OpenAI and Anthropic calls used the batch APIs at half price, and DeepInfra has no
batch API. Costs come from recorded token usage at list price; ``paid'' applies the
batch discount.

\begin{center}
\small
\begin{tabularx}{\textwidth}{@{}L{0.19\textwidth}L{0.12\textwidth}*{6}{>{\centering\arraybackslash}p{0.085\textwidth}}@{}}
\toprule
Model & Provider & Calls & Batch calls & Input tokens (M) & Output tokens (M) & List (\$) & Paid (\$) \\
\midrule
Claude Sonnet 5.5 & Anthropic & 43,840 & 43,820 & 14.24 & 3.58 & 64.28 & 32.15 \\
GPT-4.1 & OpenAI & 87,680 & 87,650 & 19.98 & 2.31 & 58.47 & 29.24 \\
Claude Opus 5.5 & Anthropic & 8,480 & 8,480 & 3.04 & 0.85 & 29.11 & 14.56 \\
DeepSeek-V3.2 & DeepInfra & 101,062 & 0 & 25.06 & 4.32 & 8.16 & 8.16 \\
Qwen3-30B-A3B & DeepInfra & 79,239 & 0 & 18.54 & 1.55 & 3.00 & 3.00 \\
Qwen3-235B-A22B & DeepInfra & 79,153 & 0 & 18.36 & 1.68 & 2.58 & 2.58 \\
Llama-3.1-8B & DeepInfra & 82,720 & 0 & 19.59 & 1.76 & 0.46 & 0.46 \\
\midrule
Total & & 482,174 & 139,950 & 118.80 & 16.05 & 166.06 & 90.14 \\
\bottomrule
\end{tabularx}
\end{center}

Per 1,000 items (USD, mean over the six datasets). A Peer Check peer costs that model's
VN call; Opus's VN call costs \$2.349 list.

\begin{center}
\small
\begin{tabularx}{\textwidth}{@{}L{0.34\textwidth}rrrr@{}}
\toprule
Answering model & VN call, list & Second sample, list & SC ($k$ calls), list & SC, paid \\
\midrule
Claude Sonnet 5.5 ($k = 3$) & 1.114 & 1.118 & 2.720 & 1.360 \\
GPT-4.1 & 0.499 & 0.499 & 1.875 & 0.937 \\
DeepSeek-V3.2 & 0.057 & 0.057 & 0.222 & 0.222 \\
Qwen3-30B-A3B & 0.033 & 0.033 & 0.120 & 0.120 \\
Qwen3-235B-A22B & 0.027 & 0.027 & 0.095 & 0.095 \\
Llama-3.1-8B & 0.005 & 0.005 & 0.018 & 0.018 \\
\bottomrule
\end{tabularx}
\end{center}

Self-critique relative to stated confidence (answer call included): ADV 5.5$\times$ for
GPT-4.1, 5.6$\times$ for Qwen3-235B, 4.5$\times$ for Qwen3-30B, 4.8$\times$ for
Llama-3.1-8B and DeepSeek-V3.2; MRG 3.1$\times$ for GPT-4.1 and 2.9$\times$ for Sonnet.

\section{Seeds, bootstrap settings and repeat-run stability}
\label{app:e}

\begin{itemize}
\item Item samples: shuffle with seed 0, first $n$ items. Each configuration ran once.
\item Item bootstrap: 2,000 multinomial resamples (seed 0), the same resample matrix for
every score on a given item set, so comparisons are paired; 95\% percentile intervals,
and 90\% intervals for the equivalence (TOST) tests.
\item Cluster bootstrap: 2,000 resamples (seed 0) of the 6 datasets or the 21 unordered
model pairs.
\item Cross-fitting: 2-fold random item splits, seeds 0--19; the self-consistency
comparison (Section 3.3) uses split seed 0, and Section 3.3 also reports it over seeds
0--19 with every score on the same items.
\item Capability correlation: 2,000 resamples of the 7 models; within-model difficulty
correlation: 1,000 item resamples.
\item Sampling seeds: OpenAI self-consistency samples send seed $i + 1$; DeepInfra and
Anthropic calls send no seed.
\end{itemize}

Repeat-run stability, range over the six datasets. Answer agreement compares the
second VN call with the first (Claude: an identical repeat request at default sampling;
others: temperature 1).

\begin{center}
\small
\begin{tabularx}{\textwidth}{@{}L{0.22\textwidth}C{0.16\textwidth}C{0.16\textwidth}C{0.16\textwidth}C{0.14\textwidth}@{}}
\toprule
Model & Answer agreement & Mean confidence change, max & SC unanimity & Accuracy change, max (pts) \\
\midrule
Claude Sonnet 5.5 & 0.977--0.996 & 0.028 & 0.968--0.996 & 0.1 \\
GPT-4.1 & 0.971--0.995 & 0.014 & 0.846--0.985 & 0.6 \\
Qwen3-30B-A3B & 0.961--0.993 & 0.035 & 0.916--0.979 & 0.5 \\
Qwen3-235B-A22B & 0.920--0.991 & 0.020 & 0.685--0.989 & 3.5 \\
DeepSeek-V3.2 & 0.852--0.980 & 0.060 & 0.646--0.951 & 1.9 \\
Llama-3.1-8B & 0.656--0.965 & 0.070 & 0.307--0.937 & 2.1 \\
\bottomrule
\end{tabularx}
\end{center}

\section{Post-hoc and exploratory choices}
\label{app:f}

These choices were made after seeing earlier results or are conventions; results that
depend on them are exploratory.

\begin{center}
\small
\begin{tabularx}{\textwidth}{@{}L{0.32\textwidth}L{0.20\textwidth}L{0.36\textwidth}@{}}
\toprule
Choice & Status & How it is handled \\
\midrule
Averaged score $s = (c_A + p_B)/2$, rather than agreement alone & exploratory, chosen after seeing agreement results & reported with agreement-only; learned-weight version cross-fitted \\
Weighting agreement by the peer's confidence ($p_B$) & exploratory & agreement-only variant reported in the repository \\
Answering model = the more accurate model of the pair & post hoc, needs labels & cross-fitted; the answering model changes between halves in 3.9\% of records \\
Gap bins 0--1, 1--2, 2--5, 5--10, $>$10 (and an earlier 2--3 / 3--5 split) & post hoc & continuous gap regression reported; earlier split in the repository \\
Peer threshold of 2 points & post hoc & slope model; leave-one-model-out regret of the decision map \\
Learned-weight grid 0, 0.05, \ldots, 1, ties $\rightarrow$ 0.5 & exploratory & cross-fitted, and leave-one-dataset-out \\
Token-probability combinations (TL on the VN answer, (TL + VN)/2, rank average) & exploratory & reported as baselines, not contributions \\
TL rescored on the VN answer as $1 - \text{confidence}$ when the labels differ & modelling assumption & stated in the methods \\
Best self-only method = maximum over TL, VN, SJ, ADV (and an extended set) & selection on labels & only cross-fitted values are quoted \\
SC with $k = 5$ ($k = 3$ for Sonnet, for cost), temperature 1, label-only prompt & design choice before the data & $k = 1$ and $k = 3$ subsamples reported \\
15 ECE bins; 80\% and 90\% coverage points & conventional & none needed \\
Benjamini--Hochberg at 5\% across cells & chosen for this revision & unadjusted counts in the repository, not shown here \\
\bottomrule
\end{tabularx}
\end{center}

\section{Selective prediction and calibration}
\label{app:g}

Within one point, Peer Check lowers the area under the risk--coverage curve (AURC, lower
is better) from 0.035 to 0.021 (difference $-0.014$, 95\% CI $-0.027$ to $-0.004$,
resampling datasets) and raises accuracy on the 90\% most confident items from 0.949 to
0.961, without hurting calibration (ECE 0.062 against 0.064). Beyond 10 points the 50/50
score is badly calibrated (ECE 0.169 against 0.087); the learned weight restores stated
confidence on every metric.

Means over cells per gap bin. A's best self-only method is chosen in-sample here, so it
is optimistic; the learned weight is fitted leave-one-dataset-out; ``B alone'' scores B's
own answers. Accuracy at $x$\% = accuracy on the $x$\% most confident items; ECE uses 15
equal-width bins.

\begin{center}
\small
\begin{tabularx}{\textwidth}{@{}C{0.09\textwidth}L{0.27\textwidth}*{6}{>{\centering\arraybackslash}X}@{}}
\toprule
Gap (pts) & Score & AUROC & AURC & Acc.\ at 80\% & Acc.\ at 90\% & ECE & Brier \\
\midrule
0--1 & A stated confidence & 0.793 & 0.035 & 0.958 & 0.949 & 0.064 & 0.064 \\
0--1 & A best self (in-sample) & 0.858 & 0.021 & 0.972 & 0.957 & 0.100 & 0.077 \\
0--1 & Peer Check 50/50 & 0.865 & 0.021 & 0.971 & 0.961 & 0.062 & 0.056 \\
0--1 & Peer Check, learned weight & 0.865 & 0.021 & 0.971 & 0.961 & 0.063 & 0.056 \\
0--1 & B alone & 0.787 & 0.038 & 0.954 & 0.945 & 0.062 & 0.067 \\
\midrule
1--2 & A stated confidence & 0.797 & 0.030 & 0.962 & 0.952 & 0.059 & 0.060 \\
1--2 & A best self (in-sample) & 0.853 & 0.018 & 0.975 & 0.960 & 0.098 & 0.071 \\
1--2 & Peer Check 50/50 & 0.841 & 0.022 & 0.968 & 0.960 & 0.059 & 0.057 \\
1--2 & Peer Check, learned weight & 0.843 & 0.022 & 0.969 & 0.960 & 0.055 & 0.056 \\
1--2 & B alone & 0.746 & 0.045 & 0.947 & 0.937 & 0.066 & 0.074 \\
\midrule
2--5 & A stated confidence & 0.827 & 0.030 & 0.964 & 0.952 & 0.068 & 0.062 \\
2--5 & A best self (in-sample) & 0.858 & 0.022 & 0.970 & 0.955 & 0.078 & 0.068 \\
2--5 & Peer Check 50/50 & 0.845 & 0.025 & 0.967 & 0.953 & 0.081 & 0.065 \\
2--5 & Peer Check, learned weight & 0.850 & 0.024 & 0.968 & 0.955 & 0.070 & 0.060 \\
2--5 & B alone & 0.700 & 0.067 & 0.924 & 0.915 & 0.078 & 0.092 \\
\bottomrule
\end{tabularx}
\end{center}

\begin{center}
\small
\begin{tabularx}{\textwidth}{@{}C{0.09\textwidth}L{0.27\textwidth}*{6}{>{\centering\arraybackslash}X}@{}}
\toprule
Gap (pts) & Score & AUROC & AURC & Acc.\ at 80\% & Acc.\ at 90\% & ECE & Brier \\
\midrule
5--10 & A stated confidence & 0.725 & 0.072 & 0.921 & 0.908 & 0.082 & 0.099 \\
5--10 & A best self (in-sample) & 0.800 & 0.051 & 0.937 & 0.918 & 0.107 & 0.108 \\
5--10 & Peer Check 50/50 & 0.732 & 0.066 & 0.919 & 0.907 & 0.098 & 0.107 \\
5--10 & Peer Check, learned weight & 0.741 & 0.065 & 0.922 & 0.910 & 0.079 & 0.096 \\
5--10 & B alone & 0.587 & 0.164 & 0.829 & 0.823 & 0.132 & 0.170 \\
\midrule
$>$10 & A stated confidence & 0.741 & 0.061 & 0.930 & 0.919 & 0.087 & 0.090 \\
$>$10 & A best self (in-sample) & 0.816 & 0.040 & 0.946 & 0.930 & 0.090 & 0.089 \\
$>$10 & Peer Check 50/50 & 0.688 & 0.064 & 0.918 & 0.914 & 0.169 & 0.134 \\
$>$10 & Peer Check, learned weight & 0.733 & 0.061 & 0.928 & 0.919 & 0.086 & 0.090 \\
$>$10 & B alone & 0.542 & 0.291 & 0.698 & 0.695 & 0.253 & 0.285 \\
\bottomrule
\end{tabularx}
\end{center}

\section{Self-assessment AUROC with intervals (Section 3.1)}
\label{app:h}

Mean AUROC over the six datasets, each method on its own answers; (TL + VN)/2 and the
second sample are scored on the VN answer. Brackets: 95\% item-bootstrap interval
within each dataset (2,000 resamples, the same resample for every method), averaged
over datasets. A blank cell = not run.

\begin{center}
\small\setlength{\tabcolsep}{5pt}
\begin{tabularx}{\textwidth}{@{}L{0.24\textwidth}*{4}{>{\centering\arraybackslash}X}@{}}
\toprule
Model (VN accuracy) & VN & TL & SJ & ADV \\
\midrule
Opus 5.5 (0.943) & 0.869 [0.842, 0.892] & & & \\
Sonnet 5.5 (0.932) & 0.837 [0.812, 0.861] & & 0.855 [0.832, 0.878] & \\
GPT-4.1 (0.908) & 0.735 [0.714, 0.755] & 0.694 [0.668, 0.721] & 0.731 [0.703, 0.760] & 0.804 [0.784, 0.825] \\
Qwen3-235B (0.891) & 0.681 [0.658, 0.705] & 0.781 [0.759, 0.803] & 0.751 [0.727, 0.774] & 0.769 [0.745, 0.793] \\
DeepSeek-V3.2 (0.881) & 0.685 [0.662, 0.709] & & 0.756 [0.735, 0.778] & 0.787 [0.766, 0.806] \\
Qwen3-30B (0.823) & 0.645 [0.626, 0.665] & 0.732 [0.713, 0.750] & 0.714 [0.691, 0.736] & 0.738 [0.719, 0.755] \\
Llama-3.1-8B (0.751) & 0.565 [0.548, 0.580] & 0.706 [0.690, 0.722] & 0.596 [0.576, 0.614] & 0.534 [0.516, 0.551] \\
\bottomrule
\end{tabularx}
\end{center}

\begin{center}
\small\setlength{\tabcolsep}{5pt}
\begin{tabularx}{\textwidth}{@{}L{0.24\textwidth}*{4}{>{\centering\arraybackslash}X}@{}}
\toprule
Model (VN accuracy) & MRG & SC vote share & Second sample & (TL + VN)/2 \\
\midrule
Opus 5.5 (0.943) & & & & \\
Sonnet 5.5 (0.932) & 0.842 [0.820, 0.864] & 0.567 [0.548, 0.588] & 0.840 [0.816, 0.865] & \\
GPT-4.1 (0.908) & 0.795 [0.775, 0.816] & 0.607 [0.586, 0.629] & 0.754 [0.732, 0.776] & 0.782 [0.760, 0.803] \\
Qwen3-235B (0.891) & & 0.569 [0.547, 0.590] & 0.756 [0.733, 0.779] & 0.793 [0.771, 0.815] \\
DeepSeek-V3.2 (0.881) & & 0.698 [0.673, 0.722] & 0.726 [0.699, 0.751] & \\
Qwen3-30B (0.823) & & 0.547 [0.533, 0.561] & 0.664 [0.645, 0.684] & 0.724 [0.705, 0.744] \\
Llama-3.1-8B (0.751) & & 0.595 [0.578, 0.614] & 0.618 [0.597, 0.637] & 0.666 [0.647, 0.685] \\
\bottomrule
\end{tabularx}
\end{center}

\section{Method details}
\label{app:i}

Calls, cost, coverage and decoding for every method defined in Section 2. Extra calls are
counted beyond the answer call; sequential depth counts the rounds of calls that must
wait for an earlier one, the answer call included. Cost is per 1,000 items at GPT-4.1 list
price, including the answer call, with the extra over a plain answer in brackets.

\begin{center}
\small
\begin{tabularx}{\textwidth}{@{}L{0.15\textwidth}C{0.08\textwidth}C{0.09\textwidth}L{0.19\textwidth}L{0.16\textwidth}L{0.17\textwidth}@{}}
\toprule
Method & Extra calls & Sequential depth & Cost per 1k items, GPT-4.1 list (incl.\ answer) & Run on & Sampling / decoding \\
\midrule
Token probabilities (TL) & 0 & 1 & \$0.30 (baseline: the answer call alone) & GPT-4.1, both Qwen models, Llama-3.1-8B & temperature 0; top-5 log-probabilities \\
Verbalized numeric (VN) & 0 & 1 & \$0.50 (+\$0.20) & all 7 & temperature 0 (Claude: API default) \\
Self-judge (SJ) & 1 & 2 & \$1.43 (+\$1.13) & 6 of 7 & temperature 0 (Claude: API default) \\
Adversarial self-critique (ADV) & 2 & 3 & \$2.70 (+\$2.40) & 5 of 7 & temperature 0, both calls \\
Merged self-critique (MRG) & 1 & 2 & \$1.55 (+\$1.25) & GPT-4.1, Sonnet & temperature 0 (Claude: API default) \\
Self-consistency (SC) & $k$ (5; 3 for Sonnet) & 1 & \$1.88 (+\$1.58) & 6 of 7 (not Opus) & temperature 1 (Claude: default sampling); OpenAI sample $i$ sends seed $i+1$ \\
Second sample (control) & 1 & 1 & about \$1.00 (+\$0.70) & 6 of 7 (not Opus) & identical VN prompt at temperature 1 (Claude: default sampling) \\
Peer Check & 1 (the peer's VN call) & 1 (runs in parallel) & \$0.50 + the peer's VN call: \$0.005 (Llama-3.1-8B) to \$2.35 (Opus) & all 21 model pairs & the peer's VN call at temperature 0 (Claude: API default) \\
Judge variant & 1 (the peer's judge call) & 2 & not costed separately & Sonnet judging GPT-4.1 (6 datasets), Opus judging Sonnet (3), GPT-4.1 judging Sonnet (6) & temperature 0 (ignored by Claude) \\
\bottomrule
\end{tabularx}
\end{center}

\section{Self-consistency vs Peer Check in detail}
\label{app:j}

At similar or lower cost, Peer Check beats self-agreement on average for every answering
model with an eligible peer; more samples shrink the margin only slightly, except for
DeepSeek-V3.2 (+0.057 with one sample, +0.016 with five). Peer Check here is the
cost-capped variant: the peer is chosen on one half of the items (split seed 0) among
models at most 2 points less accurate whose VN call costs no more, at list price, than
the answering model's $k$ self-consistency calls, and it is scored on the other half.
Self-agreement averages stated confidence with the share of self-consistency samples
that match the VN answer, using the first sample ($k = 1$), the first three ($k = 3$) or
all $k$ samples (full $k$: 5, or 3 for Sonnet). Better / worse = paired item-bootstrap
tests significant after Benjamini--Hochberg correction over all 626 self-consistency
tests (every combination of peer-selection rule, self-only score and cell in the
repository's full comparison, of which this
table shows the cost-capped rule). Over the 23 cells of the four five-sample models, the
full-$k$ margin is +0.093 (16 better, 1 worse); with Sonnet's three samples included,
+0.084 over 29 cells (21 better, 1 worse).

Entries under $k = 1$, $k = 3$ and full $k$ are Peer Check $-$ self-agreement (better / worse of cells).

\begin{center}
\small\setlength{\tabcolsep}{5pt}
\begin{tabularx}{\textwidth}{@{}L{0.17\textwidth}C{0.16\textwidth}C{0.16\textwidth}C{0.16\textwidth}C{0.11\textwidth}C{0.13\textwidth}@{}}
\toprule
Answering model ($k$) & $k = 1$, first sample & $k = 3$ subsample & Full $k$ & $k$ samples, \$/1k list & Peer call, \$/1k list (mean, range) \\
\midrule
GPT-4.1 (5) & +0.155 (6 / 0 of 6) & +0.149 (6 / 0) & +0.146 (6 / 0) & 1.875 & 1.004 (0.021--1.549) \\
Claude Sonnet 5.5 (3) & +0.052 (5 / 0 of 6) & +0.051 (5 / 0) & +0.051 (5 / 0) & 2.720 & 1.695 (0.021--3.322) \\
Qwen3-235B (5) & +0.035 (2 / 0 of 5) & +0.030 (2 / 0) & +0.026 (2 / 0) & 0.095 & 0.053 (0.035--0.075) \\
Qwen3-30B (5) & +0.180 (6 / 0 of 6) & +0.173 (6 / 0) & +0.172 (6 / 0) & 0.120 & 0.031 (0.020--0.050) \\
DeepSeek-V3.2 (5) & +0.057 (5 / 1 of 6) & +0.030 (4 / 0) & +0.016 (2 / 1) & 0.222 & 0.028 (0.020--0.034) \\
Llama-3.1-8B (5) & no eligible peer & no eligible peer & no eligible peer & 0.018 & none \\
\midrule
All & +0.098 (24 / 1 of 29) & +0.088 (23 / 0 of 29) & +0.084 (21 / 1 of 29) & & \\
\bottomrule
\end{tabularx}
\end{center}

Cost of the $k$ samples: mean over the six datasets. Peer call: mean and range over the
peers chosen per dataset and half. Source: repository analysis notes;
\texttt{paper/tables/v3\_sc\_tests.csv} and \texttt{v3\_sc\_cost.csv}.

\section{Extended related work}
\label{app:k}

\paragraph{Agreement as uncertainty.} Disagreement between models has been used as an
uncertainty signal for free-form generation, where small scale-matched open models add
an epistemic term to self-consistency \citep{hamidieh2026complementing}, and for
correctness detection, where a second model's likelihood of the first model's answer
beats within-model entropy \citep{gorbett2026disagreement}. \citet{gorbett2026disagreement}
find no link with the capability gap on MMLU but a positive one on TriviaQA, using a
likelihood score and no weaker verifiers. Cross-model consensus also beats
self-consistency for answer selection \citep{liu2026jury} and drives cost-saving cascades
\citep{kolawole2025cascading}; multi-model ensembles improve calibration on binary
prediction \citep{kruse2025information}. Within-model consistency is only a conditional
proxy for correctness, and wrong answers co-occur across model families
\citep{ding2026agree}. We do not claim the signal. We test when it beats each
self-assessment method on binary classification, including weaker partners,
self-consistency at matched cost, and a judge ablation, with costs.

\paragraph{Self-assessment.} \citet{lin2022teaching} showed that a model can be taught
to state its confidence in words. Verbalized confidence is overconfident and
model-dependent \citep{xiong2024express} and can beat token probabilities for
RLHF-tuned models \citep{tian2023calibration}; P(True)-style self-evaluation goes back
to \citet{kadavath2022know}. Critique before confidence has been studied without cost
reporting \citep{zong2025critical,li2024thinktwice}, and models defending positions
against opposition tend to raise their confidence \citep{prasad2025debate}, while our
adversarial critique lowers it, more on wrong answers. Uncertainty benchmarks rank
methods by quality \citep{vashurin2025benchmarking,wang2026systematic}.

\paragraph{Sampling and internal states.} Self-consistency takes a majority vote over a
model's own samples \citep{wang2023selfconsistency}; semantic entropy measures
disagreement among samples grouped by meaning
\citep{kuhn2023semantic,farquhar2024semantic}; SelfCheckGPT flags hallucinations where
samples contradict each other \citep{manakul2023selfcheckgpt}. On binary labels these
reduce to a vote share, which we find nearly degenerate. Probes on hidden activations can
predict whether a statement is true \citep{azaria2023internal}, but they need open
weights. \citet{xiao2026generalized} find that a model predicts its own correctness no
better than other models predict it, which fits our view that a model's knowledge of its
own errors is limited.

\paragraph{Multiple models.} FrugalGPT routes queries through a cascade of LLMs to cut
cost \citep{chen2024frugalgpt}, and LLM-Blender ranks and fuses the outputs of several
LLMs \citep{jiang2023llmblender}; both use other models to choose or improve an answer,
not to score one model's confidence. LLM evaluators favour their own generations
\citep{panickssery2024evaluators}, consistent with our finding that a peer's judgment
adds little beyond its own answer. Correlated errors also limit LLM judge panels: nine
judges from seven model families behave like about two independent votes
\citep{kohli2026judges}, the same kind of shared error that bounds what Peer Check can
catch.

\section{Held-out test 3: robustness of the confirmed primary}
\label{app:l}

All checks below were added after test 3 and are descriptive; none is part of the
registration. Contrast: SELF+P $-$ SELF with weights fit on each dataset, peer zone (61
records, 31 model-pair cells, 10 datasets, 6 answering models, 6 peers). 2,000 bootstrap
draws; $p$-values are one-sided. The estimate is the same in every row of the first table;
only the interval changes.

\begin{center}
\small
\begin{tabularx}{\textwidth}{@{}L{0.48\textwidth}C{0.13\textwidth}C{0.18\textwidth}C{0.07\textwidth}@{}}
\toprule
Bootstrap resamples & Estimate & 95\% CI & $p$ \\
\midrule
Datasets $\times$ answering models (registered) & +0.033 & [0.014, 0.052] & 0.0005 \\
Datasets only & +0.033 & [0.025, 0.042] & 0.0005 \\
Datasets $\times$ answering models $\times$ peers & +0.033 & [0.011, 0.061] & 0.0005 \\
Datasets $\times$ models, one draw shared by both roles & +0.033 & [0.015, 0.054] & 0.0005 \\
\bottomrule
\end{tabularx}
\end{center}

Leave one model out, as answering model and as peer (registered bootstrap):

\begin{center}
\small
\begin{tabularx}{\textwidth}{@{}L{0.36\textwidth}C{0.13\textwidth}C{0.15\textwidth}C{0.22\textwidth}@{}}
\toprule
Model left out & Records & Estimate & 95\% CI \\
\midrule
Claude Sonnet 5.5 & 41 & +0.031 & [0.015, 0.049] \\
Qwen3-235B & 39 & +0.038 & [0.015, 0.062] \\
Qwen3-30B & 34 & +0.033 & [0.009, 0.058] \\
DeepSeek-V3.2 & 41 & +0.033 & [0.010, 0.057] \\
Llama-3.1-8B & 52 & +0.032 & [0.011, 0.053] \\
GPT-4.1 & 37 & +0.029 & [0.012, 0.048] \\
\bottomrule
\end{tabularx}
\end{center}

Leave one dataset out: the estimate stays between +0.028 (without LegalBench
supply-chain disclosure) and +0.035 (without SelfAware), every interval above zero;
lower bounds range from 0.011 to 0.019.

Peer-zone threshold (registered: $|$gap$| < 2$) and stack regularization:

\begin{center}
\small
\begin{tabularx}{\textwidth}{@{}L{0.34\textwidth}C{0.11\textwidth}C{0.11\textwidth}C{0.14\textwidth}L{0.17\textwidth}@{}}
\toprule
Variant & Records & Datasets & Estimate & 95\% CI \\
\midrule
$|$gap$| < 1$ & 37 & 8 & +0.031 & [0.015, 0.048] \\
$|$gap$| < 2$ (registered) & 61 & 10 & +0.033 & [0.014, 0.052] \\
$|$gap$| < 3$ & 90 & 11 & +0.036 & [0.017, 0.059] \\
$|$gap$| < 5$ & 128 & 11 & +0.039 & [0.020, 0.059] \\
L2 strength 0.01 / 0.1 / 10 / 100 (registered 1) & 61 & 10 & +0.031 to +0.033 & lower bounds 0.014 to 0.015 \\
\bottomrule
\end{tabularx}
\end{center}

Zone stability. No record is in the zone on all 40 halves; the median record is in it on
62\% of halves, and 19 of the 61 records have a full-sample gap of 2 points or more. The
half-sample accuracy gap has a median standard error of 2.1 points (1.7 among records).

Cost of the peer call against the answering model's own resample (list price, 60 peer-zone
records with a resample). The peer's VN call costs a median 1.02 times the resample (0.02
to 61 times); mean cost per 1,000 items is \$0.54 for both.

\begin{center}
\small
\begin{tabularx}{\textwidth}{@{}L{0.44\textwidth}C{0.22\textwidth}C{0.20\textwidth}@{}}
\toprule
Records & SELF+P $-$ SELF+resample & 95\% CI \\
\midrule
All peer-zone records (60) & +0.029 & [0.012, 0.049] \\
Peer no more expensive than the resample (30) & +0.024 & [0.004, 0.043] \\
Peer more expensive (30) & +0.035 & [0.016, 0.069] \\
\bottomrule
\end{tabularx}
\end{center}

Source: analysis scripts and notes in the public repository (cached results only).

Fixed 50/50 Peer Check against the answering model's own signals, peer zone, same
halves, records and bootstrap as above (added after test 3; descriptive). The best single
self method is chosen on the calibration half among the answering model's VN, SJ and TL
(SJ in 53--59\% of halves).

\begin{center}
\small
\begin{tabularx}{\textwidth}{@{}L{0.28\textwidth}L{0.30\textwidth}L{0.30\textwidth}@{}}
\toprule
50/50 Peer Check minus & Test 2 (53 records, 12 datasets) & Test 3 (61 records, 10 datasets) \\
\midrule
Stated confidence & +0.101 [0.056, 0.140] & +0.053 [0.001, 0.101] \\
Best single self method & $-$0.022 [$-$0.099, +0.048] & +0.008 [$-$0.045, +0.048] \\
Fitted SELF stack & $-$0.048 [$-$0.127, +0.022] & $-$0.016 [$-$0.082, +0.027] \\
\bottomrule
\end{tabularx}
\end{center}

With a peer 2 to 10 points weaker (test 3, 90 records), the 50/50 average trails the best
single self method by 0.030 [$-$0.080, +0.014] and the SELF stack by 0.057 [0.008, 0.116].

Label budget, test 3. SELF+P $-$ SELF with both stacks fit on $m$ labelled items drawn at
random from the calibration half; evaluation always on the full other half.

\begin{center}
\small
\begin{tabularx}{\textwidth}{@{}L{0.20\textwidth}L{0.34\textwidth}L{0.34\textwidth}@{}}
\toprule
Labels ($m$) & Peer zone chosen on the full calibration half & Peer zone chosen on the same $m$ labels \\
\midrule
25 & +0.025 [0.007, 0.044] (61 records) & +0.030 [0.004, 0.058] (37 records, 8 datasets) \\
50 & +0.026 [0.007, 0.045] (61) & +0.029 [$-$0.002, +0.061] (25 records, 5 datasets) \\
100 & +0.030 [0.010, 0.052] (61) & +0.034 [0.015, 0.052] (72 records, 11 datasets) \\
200 & +0.033 [0.014, 0.054] (61) & +0.033 [0.016, 0.051] (76 records, 11 datasets) \\
All, 408--500 (registered) & +0.033 [0.014, 0.052] (61) & same \\
\bottomrule
\end{tabularx}
\end{center}

With 25 or 50 labels the zone itself is too noisy to choose well (few records), so the
right-hand column is reliable only from 100 labels. Source: analysis scripts and notes in the public repository.

\end{document}